%% file: main.tex
\documentclass[10pt,twocolumn,letterpaper]{article}
\input{preamble.tex}

\title{\vspace{-0.5em}\bfseries VeroDepth: From Feature Fusion to Multi-Scale Belief Verification for Radar--Camera Depth Estimation}
\author{%
  \rule{0pt}{18pt}Yanzhang Ren \qquad\quad Tomoaki Ohtsuki\thanks{Corresponding author.}\\[3pt]
  Keio University\\[3pt]
  {\small\hypersetup{pdfborder={0 0 0},urlcolor=black}\texttt{\{\href{mailto:yanzhang.ren@keio.jp}{yanzhang.ren}, \href{mailto:ohtsuki@keio.jp}{ohtsuki}\}@keio.jp}}%
  \rule[-14.7pt]{0pt}{0pt}
}
\hypersetup{pdfauthor={Yanzhang Ren, Tomoaki Ohtsuki},
  pdftitle={VeroDepth: From Feature Fusion to Multi-Scale Belief Verification for Radar-Camera Depth Estimation}}
\date{}
\begin{document}
\maketitle
\input{sections/00_abstract.tex}
\input{sections/01_introduction.tex}
\input{sections/02_related_work.tex}
\input{sections/03_method.tex}
\input{sections/04_experiments.tex}
\input{sections/05_discussion.tex}
\input{sections/06_conclusion.tex}
\input{sections/06_endmatter.tex}

\input{references.tex}
\clearpage
\input{sections/07_appendix.tex}
\end{document}

%% file: preamble.tex
\usepackage[margin=0.75in,columnsep=0.26in]{geometry}
\usepackage[T1]{fontenc}
\usepackage{mathptmx,amsfonts,courier}
\DeclareMathAlphabet{\mathcal}{OMS}{cmsy}{m}{n}
\DeclareSymbolFont{boldletters}{OML}{cmm}{b}{it}
\DeclareMathSymbol{\keyvec}{\mathord}{boldletters}{"14}
\newcommand{\queryvec}{\mathbf{q}}
\usepackage{amsmath,booktabs,graphicx,xcolor,microtype}
\usepackage[font=small,labelfont=bf]{caption}
\usepackage{cite}
\usepackage{hyperref}
\definecolor{linkblue}{HTML}{0071BC}
\hypersetup{
  colorlinks=true, citecolor=linkblue, linkcolor=linkblue, urlcolor=linkblue,
  bookmarksnumbered=true, pdfdisplaydoctitle=true
}
\newcommand{\method}{VeroDepth}
\newcommand{\R}{\mathbb R}
\newcommand{\softmax}{\operatorname{softmax}}
\newcommand{\up}{\operatorname{Up}}
\newcommand{\clip}{\operatorname{clip}}
\renewcommand{\paragraph}[1]{\par\vspace{1.25mm}\noindent\textbf{#1}}

%% file: sections/00_abstract.tex
\begin{abstract}
A radar return can give an accurate distance to a vehicle yet project onto the background above its roof. A depth model must then decide which pixels adopt the measured depth and which keep a more distant alternative. Fusing radar into image features leaves this decision implicit, and accuracy alone does not reveal whether the model makes it. We test this by shuffling the measured ranges among the returns of a scan. The error of \mbox{SemoDepth}, a recent state-of-the-art model, changes by less than 0.1\%. We propose \method{}, in which each pixel maintains a distribution over candidate depths, its belief, and radar evidence revises this distribution directly, a step we call verification. Pixels in the same image column can respond differently to the same return, and the belief passes to finer scales, where image detail separates surfaces within a coarse cell. \method{} depends on where each range was measured: the same shuffle raises its mean absolute error (MAE) by 7.2--18.5\%. Relative to a matched camera-only model, \method{} lowers MAE at 80~m by 4.0--9.9\% on nuScenes, ZJU-4DRadarCam and View-of-Delft, whereas adding the same scans to the decoder as rasters changes it by less than 1\%. Among the compared methods, none of which takes monocular depth predictions as input, \method{} and the compact \method{}-Lite have the lowest MAE on all three datasets. On nuScenes at 80~m, \method{} lowers MAE by 32.9\% relative to SemoDepth. Lite runs 1.8--3.2 times as fast as the full model with less than 1.6\% change in MAE at 80~m.
\end{abstract}

%% file: sections/01_introduction.tex
\section{Introduction}
Autonomous vehicles and mobile robots rely on dense metric depth to perceive and plan in 3D. A camera observes every pixel but leaves metric scale ambiguous. Automotive radar measures range directly, at low cost and in adverse weather. Radar--camera depth estimation~\cite{radarcam,cafnet,taco} therefore uses the sparse returns of a scan to anchor the depth predicted from an image. A return, however, constrains its range and image column far better than its row.

\begin{figure}[t]
\centering
\includegraphics[width=\linewidth]{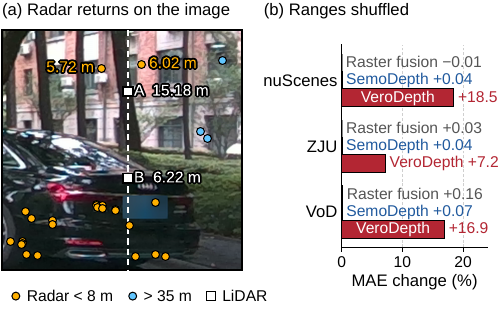}
\caption{\textbf{Does a model use where each range was measured?} (a) In a ZJU-4DRadarCam test frame, the orange returns lie at the range of the car, yet two project above its roof. In the dashed column, LiDAR measures 15.18~m at A and 6.22~m at B. (b) Change in validation MAE at 80~m when ranges are shuffled among the returns of each scan. A model that uses this pairing should respond. The MAE of \method{} rises by 7.2--18.5\%, while those of raster fusion and SemoDepth~\cite{semo} change by less than 0.2\%.}
\label{fig:teaser}
\end{figure}

Figure~\ref{fig:teaser}a shows what this uncertainty means for depth. A car and the background above its roof share an image column. Radar measures the range of the car, yet two returns at this range project above the roof, onto a background that LiDAR places more than twice as far away. The image reveals the roofline but leaves metric depth uncertain. Radar gives a precise range but little indication of where the car ends. How should the same measurement affect the two depth decisions?

Association methods learn which pixels near a return should receive its depth~\cite{rcpda,radarnet,cafnet}, and alignment methods remap a monocular depth map using the returns~\cite{radarcam,polar}. Both commit each pixel to a single depth. Recent methods instead let radar shape image features through attention or modulated selection~\cite{taco,justdepth,semo}. The decision at the roofline then stays implicit in the features, and accuracy alone does not reveal whether the model makes it.

A simple test can. A model that assigns measured ranges to particular pixels should change its prediction when ranges are exchanged between returns. We therefore shuffle the ranges among the fixed radar locations of each frame, which preserves the set of ranges but changes which range was measured where. On the validation sets of nuScenes~\cite{nuscenes}, ZJU-4DRadarCam~\cite{radarcam} and View-of-Delft~\cite{vod}, the mean absolute error (MAE) of SemoDepth~\cite{semo} changes by less than 0.1\% (Fig.~\ref{fig:teaser}b), although removing the scan raises it by 3.3--15.6\%. The model responds to the presence of radar but hardly to which range was measured where.

We propose \method{} to make this decision explicit. Each pixel maintains a distribution over candidate depths, its belief, and radar enters the network only by raising or lowering the support of each candidate, a step we call verification. Evidence from the same return can therefore favor the near surface on the car and the far surface above its roof (Fig.~\ref{fig:architecture}c). Because a return constrains its column far better than its row, each pixel queries radar and visual evidence on a grid over depth and image column. Bird's-eye-view detectors also relate radar to depth distributions, but use it to condition image features or the weights that lift them into 3D~\cite{crn,hydra,racformer}. \method{} instead revises the existing belief of each pixel.

At coarse resolution, a single cell may still straddle the roofline. \method{} therefore carries the full belief, not a point estimate, to finer scales, where pixels on either side can reconsider both depths as the image resolves the boundary. The belief is explicit at every scale, so we can measure directly what radar changes.

We train \method{} end to end without an external monocular depth foundation model. Unlike SemoDepth, it depends on where each range was measured: the shuffle raises its MAE by 7.2--18.5\%. With thinned or noisy scans, \method{} still has lower MAE than SemoDepth at every tested level (Sec.~\ref{sec:radarcontent}). In summary, we make three contributions.
\begin{itemize}\setlength\itemsep{2pt}\interlinepenalty=10000
\item \textbf{Radar verification of depth beliefs.} Radar revises a depth distribution at each pixel instead of being fused into image features. Relative to a matched camera-only model, this lowers MAE at 80~m by 9.9\% on nuScenes, 4.0\% on ZJU-4DRadarCam and 9.3\% on View-of-Delft. Adding the same scans to the decoder as image-plane rasters (raster fusion) changes MAE by less than 1\%.
\item \textbf{Pixel-specific updates carried across scales.} The pixels of a column share radar evidence but update their beliefs separately, which lowers MAE by 1.6--6.8\% relative to one update per column. Passing the full belief to the finer scale, instead of one matched only in its mean, lowers validation MAE by 4.0\% on View-of-Delft.
\item \textbf{Accuracy and efficiency.} \method{} and \method{}-Lite have lower MAE than all compared methods, none of which takes monocular depth predictions as input, at 50, 70 and 80~m on three datasets. On nuScenes at 80~m, \method{} lowers MAE by 32.9\% relative to SemoDepth. Lite keeps both verification stages and runs 1.8--3.2 times as fast as the full model.
\end{itemize}

%% file: sections/02_related_work.tex
\section{Related Work}

\paragraph{Metric alignment with sparse radar.}
Monocular models recover relative scene geometry~\cite{da}, which sparse returns can anchor in metric units. POLAR~\cite{polar} fits a scene-specific polynomial to a frozen monocular prediction and thus extends a global scale and shift to a nonlinear correction. The same mapping applies wherever a given monocular depth occurs, although the relevance of a return can change abruptly at an object boundary. Local methods calibrate each region separately~\cite{mtd} or refine the scale with learned correspondences between radar points and image patches~\cite{radarcam}. All of them inherit a single depth per pixel from an external monocular model. \method{} uses no such model and keeps competing depths at each pixel until further evidence separates them.

\paragraph{Radar--pixel association and fusion.}
Association methods search a neighborhood of a projected return for pixels at a compatible depth. Vertical expansion~\cite{lo} accommodates uncertainty in elevation but can span several surfaces. Learned association scores~\cite{rcpda,radarnet} and scene structure~\cite{sarcd} restrict this region, and CaFNet~\cite{cafnet} estimates radar confidence jointly with coarse depth. Other methods learn the interaction directly in feature space~\cite{sbd,getup}. TacoDepth~\cite{taco} organizes multi-scale attention around radar returns. JustDepth~\cite{justdepth} keeps the nearest return in each column and fuses it with the image features of that column through height-wise attention. In \mbox{SemoDepth}~\cite{semo}, radar modulates a selective state space model. These mechanisms can produce distinct features on either side of a roofline, but what a return contributes to the choice between a near and a far surface stays implicit. The authors of SemoDepth report that range noise with a standard deviation of 5~m changes its MAE by at most 0.2\%~\cite{semo}. \method{} instead applies the measurement to the competing depths themselves.

\input{sections/figure_architecture.tex}
\paragraph{Distributions over depth.}
AdaBins~\cite{adabins} reads out continuous depth from weighted bins, and \mbox{XD-RCDepth}~\cite{xd} uses depth distributions to distill a student model. A distribution can also preserve evidence for later updates. It can accumulate across video frames~\cite{neuralrgbd}, combine an image-conditioned prior with sparse range measurements~\cite{ddp}, or keep competing surfaces near boundaries in multi-view stereo~\cite{np}. \mbox{IterMVS}~\cite{itermvs} refines depth probabilities with multi-scale matching evidence. IEBins~\cite{iebins} searches in stages, each around the bin selected at the previous one, whereas \method{} passes on the full distribution. GBPN~\cite{gbpn} infers dense depth by Gaussian belief propagation between pixels, so each pixel holds one Gaussian, not several candidate depths. Guided stereo~\cite{gsm} favors disparities consistent with a measurement at a known pixel. Radar, by contrast, may give a reliable column but an uncertain row.

\paragraph{Radar and depth distributions in bird's-eye view.}
The closest designs come from 3D perception in bird's-eye view, where depth distributions lift image features into 3D~\cite{lss}. CRN~\cite{crn} encodes radar as occupancy over depth and image column and combines it with visual depth probabilities. \mbox{RaCFormer}~\cite{racformer} extends projected returns vertically to condition a depth head. Image features in HyDRa~\cite{hydra} query radar depth bins within each column to produce a feature residual. In these designs, radar refines the features or lifting weights of a perception model. In \method{}, the pixel query scores the depth bins themselves. The scores revise that pixel's belief, and the revised belief is verified again at the next scale and decoded into dense metric depth.

Association thus addresses which pixels a return concerns, and depth distributions keep several depths possible at a pixel. \method{} joins the two. Radar revises, pixel by pixel, which candidate depths gain support, and finer image features can then resolve the alternatives that remain.

%% file: sections/figure_architecture.tex
\begin{figure*}[t]
\centering
\includegraphics[width=\textwidth]{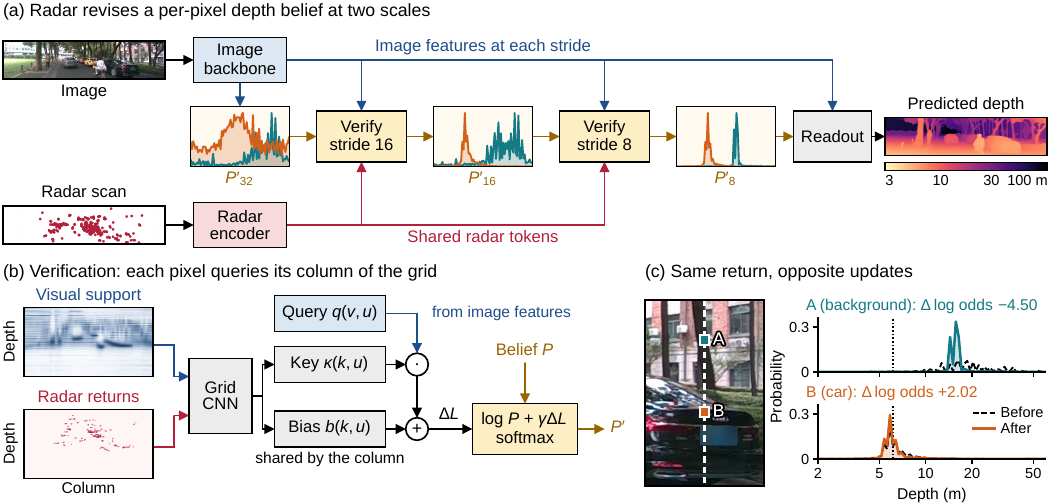}
\caption{\textbf{Each pixel keeps a depth belief, and radar revises it at two scales.} (a) Curves show the beliefs at the background (A) and the car (B) marked in (c) over 2--60~m (log scale), each scaled to its peak. Before each verification, image features refine the upsampled belief (Eq.~\eqref{eq:propagate}), a step included in the verifier boxes. The readout box includes the same step at stride~4. Lite changes only the prediction that follows. (b) Each pixel queries candidate depths in its column. The grids show visual support $O$, pooled from the beliefs over rows, and radar counts $Y$ at stride~8. Figure~\ref{fig:pipeline} shows the complete pipeline with feedback to the image features (Eq.~\eqref{eq:feedback}). (c) In this ZJU test frame, the same radar evidence lowers the near-to-far log odds by 4.50 at A and raises them by 2.02 at B. Curves show the belief before (dashed) and after (solid) the stride-8 update. The log odds (Eq.~\eqref{eq:odds}) compare the bins nearest the radar return (6.16~m, dotted) and the background LiDAR depth (15.18~m).}
\label{fig:architecture}
\end{figure*}

%% file: sections/03_method.tex
\section{Verifying Depth Beliefs with Radar}
\label{sec:method}
\subsection{Overview}
Given an RGB image, camera intrinsics, and a single radar scan, \method{} predicts a dense metric depth map $\hat{D}$ at the input resolution $H\times W$ (Fig.~\ref{fig:architecture}). At each pixel, the decoder maintains a distribution over candidate depths, which we call a depth belief. Verification updates the relative weights of these candidates using radar evidence.

A ResNet-34 encoder~\cite{resnet} and a decoder with skip connections produce image features conditioned on camera rays. The decoder initializes the belief at stride 32 and verifies it at strides 16 and 8. Each stage pools visual support over rows to compare it with radar returns (Sec.~\ref{sec:grid}), then uses a query from each pixel to update its belief (Sec.~\ref{sec:verify}). Both variants refine the belief at stride 4. The full model predicts a residual at image resolution, while \method{}-Lite (Lite) predicts the residual and upsampling weights at stride 4 (Sec.~\ref{sec:multiscale}).

\subsection{Comparing Beliefs and Radar on a Grid}
\label{sec:grid}
We index the comparison grid by depth bin $k$ and image column $u$. A projected radar return $(u_i,v_i,Z_i)$ enters the grid through its column $u_i$ and camera-axis depth $Z_i$ in meters. This representation preserves horizontal position without requiring a reliable row assignment $v_i$. Pooling over rows affects only the comparison grid, and the decoder retains a separate belief at each pixel.

At stride $s$, the decoder features $F_s$ and belief $P_s$ have spatial resolution $H_s\times W_s$. Suppressing $s$, we write $P(k,v,u)$ for the probability of bin $k$ at pixel $(v,u)$. All scales share $B=128$ bins over $[Z_{\min},Z_{\max}]=[0.5,120]\,\mathrm{m}$, with log-depth centers
\begin{equation}
 \ell_k=\log Z_{\min}+\frac{k+1/2}{B}S,\quad k=0,\ldots,B-1,
 \label{eq:bins}
\end{equation}
where $S=\log(Z_{\max}/Z_{\min})$. The comparison grid has size $B\times W_s$.

\paragraph{Visual support.}
At depth $e^{\ell_k}$, the camera ray through a cell centered at image row $v^{\mathrm{im}}$ gives the vertical coordinate $y_{k,v}=e^{\ell_k}(v^{\mathrm{im}}-c_y)/f_y$. Here $c_y$ and $f_y$ are the vertical principal point and focal length. We weight each hypothesis by an image-dependent gate $\rho$ and a function $a$ of its vertical coordinate, both learned with sigmoid outputs:
\begin{equation}
 M(k,v,u)=P(k,v,u)\,\rho(v,u)\,a(y_{k,v}).
 \label{eq:mass}
\end{equation}
Each grid cell stores the total support $O$ and a weighted mean $V$ of projected image features:
\begin{equation}
 \begin{aligned}
 O(k,u)&=\sum_v M(k,v,u),\\
 V(k,u)&=\frac{\sum_v M(k,v,u)\,\phi(F(v,u))}
 {O(k,u)+\varepsilon_{O}}.
 \end{aligned}
 \label{eq:lift}
\end{equation}
Here $\phi$ is a learned projection and $\varepsilon_{O}=10^{-3}$. Retaining $O$ distinguishes cells with similar mean features but different amounts of support.

\paragraph{Radar observations.}
We encode normalized log depth, horizontal ray coordinate, and a count of nearby returns at similar depths with a multilayer perceptron (MLP). A Transformer contextualizes the resulting tokens across the scan. We distribute each token $\mathbf{t}_i$ to at most four neighboring cells using bilinear weights $w_i(k,u)$ along the log-depth and column axes. The grid stores a soft count $Y$ and a feature sum $R$:
\begin{equation}
 \begin{aligned}
 Y(k,u)&=\sum_i w_i(k,u),\\
 R(k,u)&=\sum_i w_i(k,u)\,\psi(\mathbf{t}_i),
 \end{aligned}
 \label{eq:splat}
\end{equation}
where $\psi$ is a learned projection. Appendix~\ref{app:grid} specifies the token inputs, grid coordinates, and boundary handling.

\subsection{Pixel-Specific Belief Verification}
\label{sec:verify}
A residual convolutional network $\mathcal{G}$ compares visual and radar evidence across neighboring depths and columns:
\begin{equation}
 \begin{aligned}
 G=\mathcal{G}\big([&V,R,\log(1+O),\log(1+Y),\\
 &Y-O,C]\big).
 \end{aligned}
 \label{eq:gridinput}
\end{equation}
Brackets denote channel concatenation. The geometry channels $C$ encode log depth, horizontal viewing angle, and an approximation to angular cell width. We supply $Y-O$ as a feature without a loss on it, because a cell can have visual support even when the radar records no return.

\paragraph{From grid cells to pixels.}
Each grid cell provides a scalar $b(k,u)$ and a key $\keyvec(k,u)$ through projections $h_b$ and $\mathbf{W}_k$ of $G(k,u)$. Each pixel provides a query $\queryvec(v,u)=\mathbf{W}_q F(v,u)$. For $\queryvec,\keyvec\in\R^d$ with $d=16$, the correction is
\begin{equation}
 \Delta L(k,v,u)=b(k,u)+
 \frac{\queryvec(v,u)^\top\keyvec(k,u)}{\sqrt d}.
 \label{eq:correction}
\end{equation}
The scalar term is shared by all rows in column $u$, while the inner product scores each candidate using the features of the pixel being updated.

\paragraph{Belief update.}
We add the correction in log space:
\begin{equation}
 P'=\softmax_k\!\left(\log(P+\varepsilon)+\gamma\Delta L\right),
 \label{eq:update}
\end{equation}
where $\varepsilon=10^{-6}$ and each stage learns a separate scalar $\gamma$ initialized to zero. For bins $k$ and $j$ at one pixel, the change in log odds relative to the smoothed input is
\begin{equation}
 \log\frac{P'_k}{P'_j}-\log\frac{P_k+\varepsilon}{P_j+\varepsilon}
 =\gamma(\Delta L_k-\Delta L_j).
 \label{eq:odds}
\end{equation}
With $b$ alone, this change is identical across rows, even when the incoming beliefs differ. The query term lets the same grid evidence shift the odds by different amounts at different pixels. Table~\ref{tab:fusion} compares the two updates.

\subsection{Multi-Scale Depth Decoding}
\label{sec:multiscale}
\paragraph{Belief transfer.}
Consider a coarse cell spanning a car at 10~m and a building at 40~m. Splitting probability mass equally between them gives the same expected log depth as concentrating it at 20~m, but only the first distribution keeps both physical surfaces available to finer scales. We therefore pass the full belief from one scale to the next.

Let $h_s$ project decoder features to $B$ logits at stride $s$. We initialize $P'_{32}=\softmax_k(h_{32}(F_{32}))$. For $s\in\{16,8,4\}$, we bilinearly upsample each probability channel and refine the resulting distribution in log space:
\begin{equation}
 \begin{aligned}
 L_s&=\log\!\left(\up_s(P'_{2s})+\varepsilon\right)+h_s(F_s),\\
 P_s&=\softmax_k L_s.
 \end{aligned}
 \label{eq:propagate}
\end{equation}
Each channel represents the same depth at every stride. At strides 16 and 8, we rebuild the grid from $P_s$, $F_s$, and the same radar tokens, then apply Eq.~\eqref{eq:update} to obtain $P'_s$. Stride 8 adds finer visual features, a grid with finer columns, and the belief inherited from stride 16. At stride 4, we set $P'_4=P_4$.

\paragraph{Feature feedback.}
In parallel, a learned projection feeds the updated belief back into the decoder:
\begin{equation}
 F'_s=F_s+\mathcal{H}_s(P'_s).
 \label{eq:feedback}
\end{equation}
At stride 8, $P'_{16}$ supplies the incoming belief and $F'_{16}$ helps predict its correction through $F_8$.

\input{sections/table_main.tex}
\paragraph{Full-resolution decoding.}
At stride 4, we compute the expected log depth $\bar{\ell}_4(v,u)=\sum_k P_4(k,v,u)\ell_k$. The remaining decoder blocks predict a full-resolution residual $r_n$ in normalized log-depth units. With $\ell_{\min}=\log Z_{\min}$ and $\ell_{\max}=\log Z_{\max}$, the prediction is
\begin{equation}
 \hat{D}=\exp\!\left[\clip\!\left(\up(\bar{\ell}_4)+\tfrac{S}{2}\,r_n,
 \ell_{\min},\ell_{\max}\right)\right].
 \label{eq:readout}
\end{equation}
Here $\up$ denotes bilinear interpolation to $H\times W$, and $S/2$ converts the residual to log-depth units.

\paragraph{Compact decoding.}
Lite keeps both verification stages and all decoder operations through stride 4. At this point, $P_4$ already provides a metric depth estimate at each cell. We therefore predict a local correction and the weights needed to reconstruct the output image directly from $F'_4$, omitting the half- and full-resolution feature blocks.

Two convolutional heads operate on $F'_4$. The first predicts a scalar residual $r_4$ in normalized log-depth units. The second predicts a separate set of nine weights for each of the $4\times4$ output pixels associated with a cell. Following the convex upsampling scheme of RAFT~\cite{raft}, we normalize each set with a softmax over the cell's $3\times3$ neighborhood $\mathcal{N}(p)$. For output pixel $p$, we compute
\begin{equation}
\begin{aligned}
 z_4(q)&=\bar{\ell}_4(q)+\tfrac{S}{2}r_4(q),\\
 \hat{\ell}(p)&=\sum_{q\in\mathcal{N}(p)}w_{p,q}\,z_4(q).
\end{aligned}
\label{eq:lite}
\end{equation}
We clip $\hat{\ell}$ to $[\ell_{\min},\ell_{\max}]$ and exponentiate it as in Eq.~\eqref{eq:readout}. Both heads use a $3\times3$ convolution, SiLU and a $1\times1$ projection, with 64 and 128 hidden channels, respectively. We start from a zero residual and near-bilinear weights.

\subsection{Training Objective}
We supervise the final prediction with LiDAR depth. Following SemoDepth~\cite{semo}, we combine a normalized log-depth $\ell_1$ loss, a metric Huber loss, a log-depth gradient loss, and a single-scan metric $\ell_1$ loss. We also include a frame-wise single-scan root mean squared error (RMSE) term and a microbatch log-depth term:
\begin{equation}
 \begin{aligned}
 \mathcal{L}={}&\mathcal{L}_{\log}+\mathcal{L}_h+0.5\mathcal{L}_g
 +\lambda_s\mathcal{L}_s\\
 &+\lambda_r\mathcal{L}_r+0.5\mathcal{L}_{\mathrm{aux}}.
 \end{aligned}
 \label{eq:loss}
\end{equation}
The Huber and gradient terms use the reference map, whereas $\mathcal{L}_{\log}$ uses single-scan labels when available and the reference map otherwise. $\mathcal{L}_{\mathrm{aux}}$ reduces the single-scan log-depth error separately within each microbatch. We apply no direct supervision to intermediate bins. Appendix~\ref{app:objectives} gives the loss definitions and weights.

%% file: sections/table_main.tex
\begin{table*}[t]
\centering
\caption{\textbf{Both \method{} variants have lower MAE than every compared method on all three datasets.} We report MAE and RMSE in millimeters ($\downarrow$) at three maximum evaluation distances. No method takes monocular depth predictions as input. For each dataset and metric, the best result is \textbf{bold} and the second best is \underline{underlined}.}
\label{tab:main}
\small
\setlength{\tabcolsep}{5pt}
\renewcommand{\arraystretch}{1.11}
\begin{tabular*}{\textwidth}{@{\extracolsep{\fill}}lrrrrrr@{}}
\toprule
 & \multicolumn{2}{c}{$0$--$50$ m} & \multicolumn{2}{c}{$0$--$70$ m} & \multicolumn{2}{c}{$0$--$80$ m}\\
\cmidrule(lr){2-3}\cmidrule(lr){4-5}\cmidrule(l){6-7}
Method & MAE & RMSE & MAE & RMSE & MAE & RMSE\\
\midrule
\multicolumn{7}{@{}l}{\textbf{nuScenes} \enspace Validation, 5,869 frames}\\
Singh et al.~\cite{radarnet} (CVPR 2023)$^{\dagger}$ & 1734.9 & 3658.2 & 2104.8 & 4630.2 & 2211.5 & 4940.8\\
Li et al.~\cite{sbd} (ECCV 2024)$^{\dagger}$ & 1703.5 & 3678.3 & 2127.6 & 4743.4 & 2264.6 & 5129.1\\
GET-UP~\cite{getup} (WACV 2025) & 1241.0 & 2857.0 & 1541.0 & 3657.0 & 1632.0 & 3932.0\\
CaFNet + R2MC~\cite{chen25} (Appl. Opt. 2025) & 1518.0 & 3366.0 & 1895.0 & 4339.0 & 2013.0 & 4689.0\\
TacoDepth~\cite{taco} (CVPR 2025) & 1423.6 & 3275.8 & 1712.6 & 3960.5 & 1833.4 & 4150.2\\
JustDepth~\cite{justdepth} (RA-L 2026)$^{\dagger}$ & 1352.9 & 3321.1 & 1700.3 & 4345.4 & 1800.6 & 4665.5\\
SemoDepth~\cite{semo} (NeurIPS 2026)$^{\dagger}$ & 937.3 & 2787.6 & 1198.7 & 3634.1 & 1284.6 & 3950.6\\
\specialrule{0.35pt}{2pt}{2pt}
\method{}-Lite (Ours) & \underline{646.4} & \underline{2160.0} & \underline{814.1} & \underline{2822.3} & \underline{876.2} & \underline{3116.8}\\
\method{} (Ours) & \textbf{633.8} & \textbf{2152.0} & \textbf{799.6} & \textbf{2797.2} & \textbf{862.5} & \textbf{3091.4}\\
\midrule
\multicolumn{7}{@{}l}{\textbf{ZJU-4DRadarCam} \enspace Test, 4,097 frames}\\
Singh et al.~\cite{radarnet} (CVPR 2023) & 1785.4 & 3704.6 & 1932.7 & 4137.1 & 1979.5 & 4309.3\\
Li et al.~\cite{sbd} (ECCV 2024)$^{\S}$ & 1424.4 & 3267.5 & 1520.0 & 3593.4 & 1548.4 & 3708.1\\
GET-UP~\cite{getup} (WACV 2025)$^{\S}$ & 1483.9 & 3220.5 & 1651.5 & 3711.7 & 1699.7 & 3882.6\\
FusionNet + R2MC~\cite{chen25} (Appl. Opt. 2025) & 1274.0 & 3036.0 & 1369.0 & 3347.0 & 1397.0 & 3461.0\\
TacoDepth~\cite{taco} (CVPR 2025) & 1120.1 & 2686.7 & 1181.8 & 2906.3 & 1201.1 & 2990.7\\
JustDepth~\cite{justdepth} (RA-L 2026)$^{\dagger}$ & 1095.5 & 2822.3 & 1174.2 & 3167.1 & 1198.5 & 3285.4\\
SemoDepth~\cite{semo} (NeurIPS 2026)$^{\dagger}$ & 1029.2 & 2631.6 & 1111.7 & 2946.9 & 1137.2 & 3053.0\\
\specialrule{0.35pt}{2pt}{2pt}
\method{}-Lite (Ours) & \textbf{931.0} & \underline{2544.3} & \textbf{999.9} & \underline{2834.4} & \textbf{1020.2} & \underline{2932.4}\\
\method{} (Ours) & \underline{937.9} & \textbf{2524.2} & \underline{1005.9} & \textbf{2811.2} & \underline{1026.2} & \textbf{2908.9}\\
\midrule
\multicolumn{7}{@{}l}{\textbf{View-of-Delft} \enspace Test, 2,247 frames}\\
Singh et al.~\cite{radarnet} (CVPR 2023)$^{\S}$ & 2944.8 & 6113.2 & 3428.9 & 7331.9 & 3597.0 & 7809.2\\
Li et al.~\cite{sbd} (ECCV 2024)$^{\S}$ & 2909.9 & 5746.4 & 3408.3 & 6914.7 & 3584.0 & 7375.2\\
GET-UP~\cite{getup} (WACV 2025)$^{\S}$ & 2330.0 & \textbf{4565.0} & 2758.0 & \textbf{5678.0} & 2917.3 & \textbf{6145.1}\\
FusionNet + R2MC~\cite{chen25} (Appl. Opt. 2025) & 2216.0 & 4958.0 & 2546.0 & \underline{5896.0} & 2680.0 & 6322.0\\
TacoDepth~\cite{taco} (CVPR 2025) & -- & -- & -- & -- & -- & --\\
JustDepth~\cite{justdepth} (RA-L 2026)$^{\ddagger}$ & 2276.5 & 4928.1 & 2687.7 & 6120.4 & 2825.3 & 6544.5\\
SemoDepth~\cite{semo} (NeurIPS 2026)$^{\ddagger}$ & 2242.2 & 4937.4 & 2602.0 & 5994.2 & 2741.4 & 6435.4\\
\specialrule{0.35pt}{2pt}{2pt}
\method{}-Lite (Ours) & \underline{2090.0} & \underline{4816.8} & \underline{2458.6} & 5926.3 & \underline{2581.0} & 6322.1\\
\method{} (Ours) & \textbf{2087.4} & 4820.2 & \textbf{2448.0} & 5916.4 & \textbf{2568.8} & \underline{6306.2}\\
\bottomrule
\end{tabular*}
\par\smallskip
\begin{minipage}{\textwidth}\footnotesize
$^{\dagger}$We evaluated released checkpoints on the same frames and reference depths as \method{}.
$^{\ddagger}$We retrained JustDepth and SemoDepth on VoD with single-scan LiDAR supervision (Appendix~\ref{app:train}). $^{\S}$Results reported by POLAR~\cite{polar}. Unmarked external results are published values under their original protocols (Appendix~\ref{app:baselines}).
R2MC uses a monocular depth model to supervise training. Dashes indicate unavailable results.
\end{minipage}
\end{table*}

%% file: sections/04_experiments.tex
\section{Experiments}
\subsection{Experimental Setup}
\label{sec:experimental-setup}
Both variants take one RGB image, camera intrinsics and one radar scan. We evaluate camera-axis depth against sparse LiDAR measurements on three datasets.

\paragraph{nuScenes.}
We use the front camera of nuScenes~\cite{nuscenes}. The training and validation splits contain 27,430 frames from 700 scenes and 5,869 frames from 150 scenes, respectively. We select the checkpoint and report results on the same validation split. We evaluate at the full $900\times1600$ resolution against a single LiDAR sweep per frame.

\paragraph{ZJU-4DRadarCam.}
ZJU-4DRadarCam~\cite{radarcam} provides synchronized images and 4D radar measurements from a ground robot. We use 26,055 training, 3,257 validation, and 4,097 test frames. Following prior work~\cite{semo}, we crop the images to $300\times1280$ and evaluate on the sparse LiDAR map. We select checkpoints on validation data and report results on the test split (Appendix~\ref{app:selection}).

\paragraph{View-of-Delft.}
View-of-Delft (VoD)~\cite{vod} pairs camera images with 4D radar scans. We train on 5,139 frames, select the checkpoint on 1,296 validation frames, and evaluate on the 2,247 official test frames. We evaluate on the lower half of the image ($608\times1936$). We project the current LiDAR scan into the image and retain the nearest depth at each pixel.

\paragraph{Evaluation metrics.}
Following TacoDepth~\cite{taco} and SemoDepth~\cite{semo}, we report MAE and RMSE in millimeters at distance limits of 50, 70 and 80~m. For each limit $T$, we evaluate valid reference depths in $(0,T]$ and clip predictions to $[0.5,T]$~m. We compute each metric per frame and average over frames with at least one valid reference pixel.

\paragraph{Implementation details.}
We train both variants on one RTX~4090 with AdamW, bfloat16 (BF16) mixed precision, linear warmup and cosine decay. Effective batch sizes are 12 on nuScenes and 16 on ZJU and VoD. We select the exponential moving average (EMA) weights with the lowest validation MAE at 80~m (Appendix~\ref{app:selection}).

\subsection{State-of-the-Art Comparisons}
\label{sec:main-results}
We compare with seven external methods, none of which takes monocular depth predictions as input. This scope excludes methods that refine such predictions~\cite{radarcam,polar}. Both \method{} variants achieve lower MAE than every external baseline in all nine settings of Table~\ref{tab:main}, and the full model has the lowest RMSE in all six on nuScenes and ZJU. We use one checkpoint per model and dataset across all three limits. Table~\ref{tab:main} compares complete systems, which also differ in architecture and training. Section~\ref{sec:verification} isolates the contribution of radar with matched models.

\paragraph{nuScenes.}
The largest gains occur on nuScenes. Compared with SemoDepth~\cite{semo}, which has the lowest external MAE at all three limits, \method{} reduces MAE by 32.4--33.3\% and RMSE by 21.7--23.0\%. Lite ranks second in both metrics at all limits. At 80~m, it lowers MAE from 1284.6 to 876.2~mm and RMSE from 3950.6 to 3116.8~mm relative to SemoDepth.

\paragraph{ZJU-4DRadarCam.}
The two variants are close, with Lite lowest in MAE and the full model lowest in RMSE at all three limits. At 80~m, MAE is 1020.2~mm for Lite and 1026.2~mm for the full model, 10.3\% and 9.8\% below SemoDepth. The RMSE of the full model is 2908.9~mm, compared with 2990.7~mm for TacoDepth.

\paragraph{View-of-Delft.}
On the 2,247 official test frames, \method{} outperforms both retrained baselines in MAE and RMSE at all three limits. At 80~m, it reduces MAE by 9.1\% relative to JustDepth and 6.3\% relative to SemoDepth. Compared with the published results for FusionNet with R2MC~\cite{chen25}, \method{} achieves lower MAE at all three limits.

\subsection{Effectiveness of Belief Verification}
\label{sec:verification}
\begin{table*}[t]
\centering
\caption{\textbf{Pixel-specific belief verification gives the lowest error on all three datasets.} MAE and RMSE in mm up to 80~m ($\downarrow$) on the splits in Table~\ref{tab:main}. All rows share the visual backbone and training protocol and use seed~0. Raster fusion adds projected radar features to the decoder. Column-wise verification applies one belief correction to all pixels in a column. Grid feature fusion queries the same grid at each pixel but updates features instead of the belief. Bold marks the lowest error in each column. Differences in the text use unrounded values.}
\label{tab:fusion}
\small\setlength{\tabcolsep}{4pt}
\begin{tabular*}{\textwidth}{@{\extracolsep{\fill}}lrrrrrr@{}}
\toprule
 & \multicolumn{2}{c}{nuScenes val} & \multicolumn{2}{c}{ZJU test} & \multicolumn{2}{c}{VoD test}\\
\cmidrule(lr){2-3}\cmidrule(lr){4-5}\cmidrule(l){6-7}
Method & MAE & RMSE & MAE & RMSE & MAE & RMSE\\
\midrule
Camera only & 957.3 & 3283.7 & 1069.0 & 2942.5 & 2832.2 & 6522.4\\
Raster fusion & 948.5 & 3254.7 & 1073.0 & 2959.9 & 2830.5 & 6494.1\\
Column-wise verification & 885.0 & 3127.3 & 1042.6 & 2938.2 & 2755.5 & 6474.6\\
Grid feature fusion & 872.1 & 3101.5 & 1040.4 & 2917.2 & 2717.1 & 6387.4\\
\method{} (Ours) & \textbf{862.5} & \textbf{3091.4} & \textbf{1026.2} & \textbf{2908.9} & \textbf{2568.8} & \textbf{6306.2}\\
\bottomrule
\end{tabular*}
\end{table*}

\paragraph{Radar integration.}
Table~\ref{tab:fusion} fixes the visual backbone and training protocol and changes only how radar enters the model. Relative to the camera-only model, \method{} reduces MAE by 9.9\% on nuScenes, 4.0\% on ZJU and 9.3\% on VoD. Raster fusion of the same scans in the decoder changes MAE by less than 1\% on each dataset (Appendix~\ref{app:gridcontrol} covers another raster design). \method{} improves on raster fusion by 86.0, 46.8 and 261.7~mm, respectively. On VoD, it yields lower MAE in 2,007 of 2,247 frames (95\% paired interval for the mean gain $[207.9, 311.1]$~mm).

Even without radar, the matched model has lower MAE than SemoDepth on nuScenes and ZJU (Table~\ref{tab:main}), and radar lowers it by a further 9.9\% and 4.0\%. On VoD, the camera-only model has higher MAE than SemoDepth, and radar verification puts \method{} ahead. On nuScenes, the radar gain is 13.0\% at night and 12.5\% in rain (Appendix~\ref{app:conditions}).

\paragraph{Pixel-specific corrections.}
Removing the query--key term in Eq.~\eqref{eq:correction} gives all pixels in a column the same correction, although each pixel keeps its own belief. Restoring this term reduces MAE/RMSE by 2.5\%/1.1\% on nuScenes, 1.6\%/1.0\% on ZJU and 6.8\%/2.6\% on VoD. On the VoD validation set, MAE falls by 7.9\% (Table~\ref{tab:ablation}).

\paragraph{Revising beliefs rather than features.}
A second control keeps the pixel-specific queries but uses their scores to pool grid features instead of revising the belief. Compared with this grid feature fusion, \method{} reduces MAE by 148.2~mm on VoD and by a smaller 9.6 and 14.2~mm on nuScenes and ZJU, with lower RMSE on all three (Table~\ref{tab:fusion}, Appendix~\ref{app:gridcontrol}).

\begin{table*}[t]
\centering
\caption{\textbf{Verification recovers missed depths and keeps over 98\% of those already ranked high.} A hit means that the reference bin ranks among the 16 most probable of 128 bins. Recovery is the percentage of misses that become hits, and retention is the percentage of hits that remain hits. The last two columns give final MAE for pixels missed both at initialization and immediately before stride-16 verification, grouped by whether that update recovers the reference bin.}
\label{tab:recovery}
\small\setlength{\tabcolsep}{4pt}
\begin{tabular*}{\textwidth}{@{\extracolsep{\fill}}lrrrrrr@{}}
\toprule
&\multicolumn{2}{c}{Stride 16 (\%)}&\multicolumn{2}{c}{Stride 8 (\%)}&\multicolumn{2}{c}{Final MAE (mm)}\\
\cmidrule(lr){2-3}\cmidrule(lr){4-5}\cmidrule(l){6-7}
Dataset & Recovery & Retention & Recovery & Retention & Recovered & Still missed\\
\midrule
nuScenes & 40.0 & 99.1 & 8.7 & 99.0 & 1466.9 & 3029.8\\
ZJU & 29.0 & 99.5 & 33.5 & 99.6 & 660.0 & 3129.0\\
VoD & 52.3 & 98.2 & 23.3 & 98.7 & 3280.7 & 9110.9\\
\bottomrule
\end{tabular*}
\end{table*}

\paragraph{Depth hypothesis recovery.}
We track the reference bin, which contains the LiDAR depth, at each labeled pixel in 256 evenly spaced validation frames per dataset. At stride 16, verification recovers 29.0--52.3\% of the reference bins that rank outside the top 16, while retaining over 98\% of those inside it on every dataset (Table~\ref{tab:recovery}). It recovers 8.7 to 12.1 times as many as it displaces. Among pixels missed both at initialization and just before this update, those recovered have less than half the final MAE of those still missed. This links candidate ranking to the final output, although the groups may differ in difficulty.

\begin{figure}[!t]
\centering
\includegraphics[width=\linewidth]{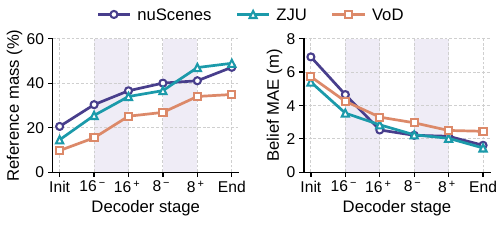}
\caption{\textbf{Each verification moves probability toward the reference depth.} Shading marks the two verification steps. Reference mass is the probability within two bins of the reference bin, and belief MAE is the error of the expected depth. The superscripts $-$ and $+$ indicate the states before and after verification. Init and End denote the stride-32 and stride-4 beliefs. The final residual is excluded.}
\label{fig:verification}
\end{figure}

\paragraph{Analysis of belief updates.}
At the same pixels, we also measure the probability mass within two bins of the reference bin $k^*$ and the depth decoded from the expected log depth:
\begin{equation}
 M(P)=\sum_{|k-k^*|\leq 2}P(k),\qquad
 d(P)=\exp\!\left(\sum_k P(k)\ell_k\right).
\end{equation}
Both updates increase mean reference mass and reduce the MAE of $d(P)$ on all three datasets (Fig.~\ref{fig:verification}). At stride 16, the largest drop is 2.12~m on nuScenes. The update at stride 8 further reduces the MAE of $d(P)$ by 61, 208 and 463~mm on nuScenes, ZJU and VoD, respectively, and improves at least 78\% of sampled frames on each dataset.

\paragraph{Row-dependent responses.}
We test whether updates for the same radar depth differ across the rows of a column. We pair a row whose LiDAR depth agrees with the return with a nearby row at a different depth. For both rows, we compare the radar bin $k_r$ with the alternative depth bin $k_a$ of the second row. The change in log odds at row $v$ is
\begin{equation}
 \Delta_{\mathrm{row}}(v)=\gamma[\Delta L(k_r,v,u)-\Delta L(k_a,v,u)].
\end{equation}
Subtracting the two rows' scores cancels the column term in Eq.~\eqref{eq:correction}. A positive difference means that the update favors the radar depth more strongly at the compatible row.

\begin{figure}[!t]
\centering
\includegraphics[width=\linewidth]{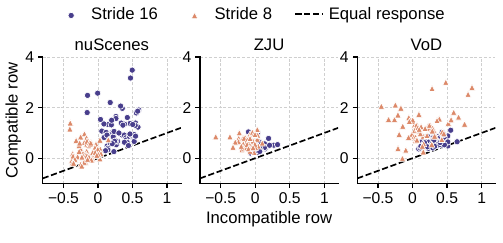}
\caption{\textbf{The same return favors the row that agrees with it.} Each point is the mean log-odds change over matched returns in one validation frame. In 381 of 384 frame--scale comparisons, the point lies above the diagonal and favors the compatible row. A column-wise update lies on the diagonal by construction.}
\label{fig:paired}
\end{figure}

\begingroup\interlinepenalty=10000\relax
Across 64 validation frames per dataset, the mean log-odds change favors the compatible row in 381 of 384 frame--scale comparisons (Fig.~\ref{fig:paired}). The mean differences at strides 16 and 8 are 0.88 and 0.44 on nuScenes, 0.39 and 0.72 on ZJU, and 0.33 and 1.10 on VoD. Depth agreement serves as a proxy for physical correspondence.
\par\endgroup

\subsection{Ablation Studies}
\label{sec:ablations}
We retrain two variants on VoD (Table~\ref{tab:ablation}) and otherwise probe frozen models. All errors are on validation frames up to 80~m.

\begin{table}[!t]
\centering
\caption{\textbf{Pixel-specific updates and full belief transfer both lower error on VoD.} All runs share the backbone, losses, training schedule and seed (0). We select checkpoints by MAE on 1,296 validation frames. Errors are in mm.}
\label{tab:ablation}
\small\setlength{\tabcolsep}{2pt}
\begin{tabular*}{\linewidth}{@{\extracolsep{\fill}}lrrr@{}}
\toprule
Variant & MAE $\downarrow$ & RMSE $\downarrow$ & $\Delta$MAE\\
\midrule
Column-wise verification & 2670.9 & 6005.4 & $+210.8$\\
Mean-only transfer & 2561.8 & 5942.0 & $+101.7$\\
\method{} (Ours) & \textbf{2460.1} & \textbf{5889.8} & --\\
\bottomrule
\end{tabular*}
\end{table}

\begin{figure}[!t]
\centering
\includegraphics[width=.94\linewidth]{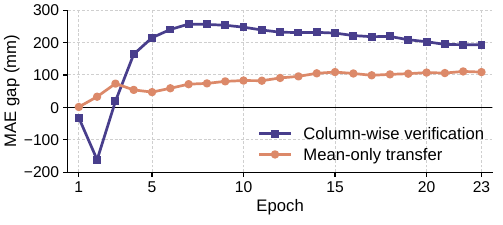}
\caption{\textbf{\method{} stays ahead of both controls from epoch 3 on.} Curves show the VoD validation MAE of each variant minus that of \method{} at the same epoch. Positive values favor \method{}.}
\label{fig:training-controls}
\end{figure}

\paragraph{Cross-scale belief transfer.}
To isolate what the distribution carries beyond its mean, we retrain a variant on VoD that changes only the explicit path from stride 16 to stride 8. This mean-only variant reweights the radar-free belief for the same image to match the updated mean log depth (Appendix~\ref{app:transfer}). Both stages still receive the full scan, and feature feedback retains the full distribution. Under the same training schedule, full transfer lowers validation MAE by 101.7~mm (4.0\%) relative to mean-only transfer (Table~\ref{tab:ablation}). From epoch 3 through epoch 23, \method{} outperforms both this variant and column-wise verification at every epoch (Fig.~\ref{fig:training-controls}).

Two beliefs can predict the same depth while ranking the correct hypothesis differently. Within the mean-only variant, we compare the updated belief with the distribution passed to stride 8. Mean matching preserves the point estimate, yet the fraction of labeled pixels whose reference bin ranks in the top 16 falls from 83.72\% to 80.05\%, averaged over 256 VoD frames. The hit rate drops in 231 of these frames. The gap in accuracy also reflects how the transfer rule affects learning (Appendix~\ref{app:transfer}).

\begin{table}[!t]
\centering
\caption{\textbf{The stride-8 update lowers MAE on all three datasets.} MAE (mm) on 64 validation frames per dataset. Percentages give the fraction of returns available at each stride. Skip disables the stride-8 belief update. Bold marks the lowest MAE per dataset.}
\label{tab:access}
\small
\begin{tabular*}{\linewidth}{@{\extracolsep{\fill}}ccrrr@{}}
\toprule
Stride 16 & Stride 8 & nuScenes & ZJU & VoD\\
\midrule
100\% & 100\% & 828.4 & \textbf{780.0} & \textbf{2412.1}\\
50\% & 100\% & 879.1 & 782.8 & 2464.6\\
0\% & 100\% & 1090.1 & 805.9 & 2715.6\\
100\% & 50\% & 828.2 & 781.8 & 2424.6\\
100\% & 0\% & \textbf{828.1} & 789.9 & 2454.5\\
0\% & 0\% & 1096.4 & 838.4 & 2813.9\\
100\% & Skip & 844.0 & 869.4 & 2645.2\\
\bottomrule
\end{tabular*}
\end{table}

\paragraph{Multi-scale verification.}
Skipping the stride-8 update raises MAE by 15.6, 89.4 and 233.1~mm on nuScenes, ZJU and VoD (Table~\ref{tab:access}). Even without direct radar input at stride 8, the verifier can refine the incoming belief using finer visual features. On the 64 VoD frames, a controlled decomposition attributes the largest share of the radar gain to the belief propagated from stride 16 (330.9 of 401.7~mm, Appendix~\ref{app:component}).

\begin{table}[!t]
\centering
\caption{\textbf{Replacing the belief costs more than replacing the residual.} Increase in MAE (mm) when one term in Eq.~\eqref{eq:readout} comes from a second pass on the same image. The other term is unchanged.}
\label{tab:component}
\small\setlength{\tabcolsep}{2pt}
\begin{tabular*}{\linewidth}{@{\extracolsep{\fill}}lrrr@{}}
\toprule
Replaced term & nuScenes & ZJU & VoD\\
\midrule
\multicolumn{4}{@{}l}{\emph{No returns in second pass (full validation sets)}}\\
Radar-free belief & 294.3 & 55.4 & 388.9\\
Radar-free residual & 185.2 & 0.6 & 0.4\\
\midrule
\multicolumn{4}{@{}l}{\emph{Half the returns in second pass (256 frames each)}}\\
Belief & 68.4 & 5.8 & 71.0\\
Residual & 47.4 & $<$0.1 & $<$0.1\\
\bottomrule
\end{tabular*}
\end{table}

\paragraph{Radar information at readout.}
We test the stride-4 expected log depth and the decoder residual separately. Across all three datasets, replacing the belief term raises MAE more than replacing the residual, whether we remove all returns or only half (Table~\ref{tab:component}). With the radar-free belief, MAE increases on 98.2\% of nuScenes frames, 99.6\% of ZJU frames and 98.4\% of VoD frames. The residual also carries substantial radar information on nuScenes, where replacing it costs 185.2~mm.

\paragraph{Belief initialization.}
The trained verifier relies on image-specific depth hypotheses. On 256 VoD frames, replacing the initial belief with a uniform distribution raises MAE by 1047.8~mm, and substituting a belief from another frame, which keeps realistic distribution shapes, raises it by 1185.3~mm. Appendix~\ref{sec:diagnosis} examines visual corrections, feature feedback and decoder context.

\subsection{Dependence on Radar Measurements}
\label{sec:radarcontent}

\begin{table}[!t]
\centering
\caption{\textbf{\method{} depends on where ranges were measured, whereas SemoDepth hardly does.} Clean MAE at 80~m (mm) and percentage change from each model's clean input. We use 5,869 nuScenes, 3,257 ZJU and 1,296 VoD validation frames. Bold marks lower clean MAE. Table~\ref{tab:abserror} gives absolute errors.}
\label{tab:radarcontent}
\small\setlength{\tabcolsep}{1.7pt}
\begin{tabular*}{\linewidth}{@{\extracolsep{\fill}}lrrrr@{}}
\toprule
& Clean & \multicolumn{3}{c}{$\Delta$MAE (\%)}\\
\cmidrule(l){3-5}
Model & MAE $\downarrow$ & Removed & Shuffled & Replaced\\
\midrule
\multicolumn{5}{@{}l}{\emph{nuScenes}}\\
SemoDepth & 1284.6 & $+3.33$ & $+0.04$ & $+0.45$\\
\method{} & \textbf{862.5} & $+30.53$ & $+18.47$ & $+37.16$\\
\midrule
\multicolumn{5}{@{}l}{\emph{ZJU-4DRadarCam}}\\
SemoDepth & 889.6 & $+15.56$ & $+0.04$ & $+0.08$\\
\method{} & \textbf{805.3} & $+6.88$ & $+7.21$ & $+12.96$\\
\midrule
\multicolumn{5}{@{}l}{\emph{View-of-Delft}}\\
SemoDepth & 2749.4 & $+4.70$ & $+0.07$ & $+0.78$\\
\method{} & \textbf{2460.1} & $+15.82$ & $+16.94$ & $+24.47$\\
\bottomrule
\end{tabular*}
\end{table}

\paragraph{Measurement dependence.}
As in modality permutation tests~\cite{perceptual}, we perturb the radar input to see which information a model uses. Removing radar eliminates both the return locations and the measured ranges. Shuffling ranges within a frame preserves both sets but changes their pairing. Replacing the scan with one from another frame breaks its correspondence with the image. We apply identical perturbations to \method{} and SemoDepth before model-specific preprocessing (Table~\ref{tab:radarcontent}) and test raster fusion with separate permutations (Appendix~\ref{app:perturbation}). On all three datasets, shuffling changes the MAE of raster fusion and SemoDepth by less than 0.2\%, whereas that of \method{} rises by 7.2--18.5\%. The noise test of the SemoDepth authors likewise shows that their model hardly responds to the exact depth of the returns~\cite{semo}. \method{} instead relies on where each range was measured.

\begin{figure}[!t]
\centering
\includegraphics[width=\linewidth]{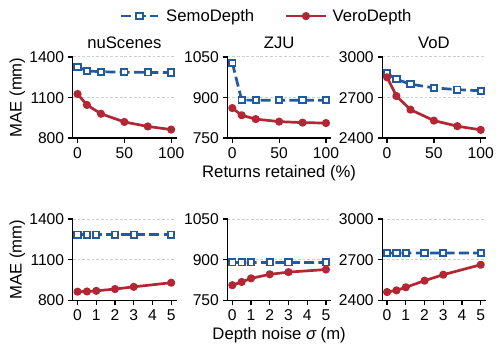}
\caption{\textbf{\method{} keeps lower MAE than SemoDepth with sparse or noisy radar.} Validation MAE at 80~m. Both rows use the same vertical scale within each dataset. Lower is better.}
\label{fig:radarcurves}
\end{figure}

\paragraph{Sparse and noisy scans.}
To evaluate accuracy when measurements become sparse or noisy, we thin each scan using nested subsets and, in a separate experiment, retain all returns and add independent zero-mean Gaussian noise to their depths. Both models receive the same subsets and noise samples (Appendix~\ref{app:protocol}). \method{} has lower absolute MAE than SemoDepth at every tested retention ratio and noise level on all three datasets (Fig.~\ref{fig:radarcurves}). At $\sigma=5$~m, its MAE is 928.9, 863.3 and 2662.0~mm on nuScenes, ZJU and VoD, compared with 1284.6, 889.7 and 2749.5~mm for SemoDepth.

\begin{figure*}[!t]
\centering
\includegraphics[width=\textwidth]{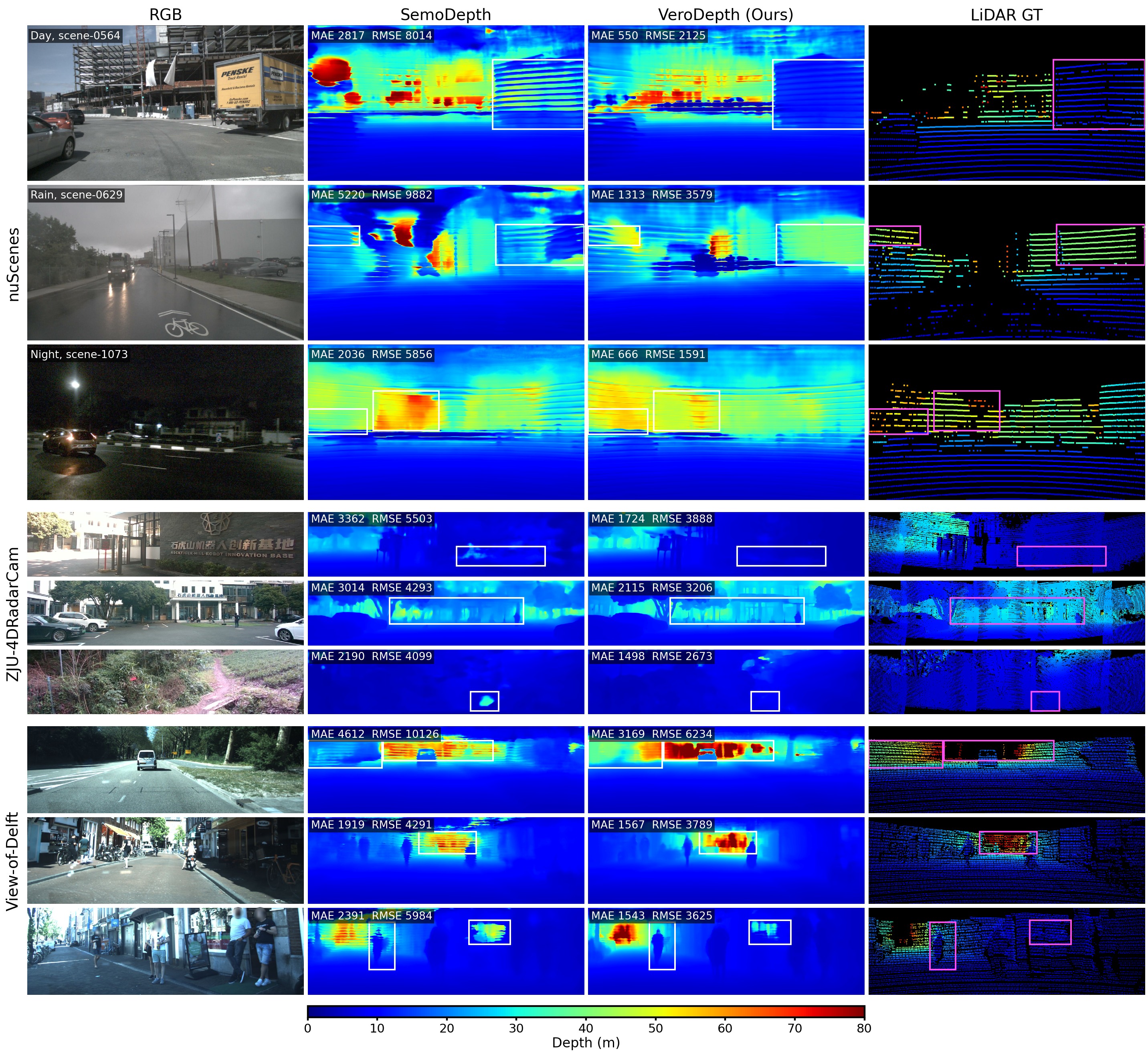}
\caption{\textbf{Selected predictions on nuScenes validation (rows 1--3), ZJU test (4--6) and VoD test (7--9).} Each row shows RGB, SemoDepth, \method{} and single-sweep LiDAR on a shared 0--80~m depth scale. Black marks missing LiDAR. Points are enlarged for display only. Labels report full-frame MAE and RMSE (mm) at 80~m for the displayed CPU FP32 predictions using the checkpoints in Table~\ref{tab:main}. Box errors use the original valid LiDAR pixels. Faces are blurred.}
\label{fig:qualitative}
\end{figure*}

\subsection{Accuracy--Efficiency Trade-off}
\label{sec:lite}
\method{}-Lite retains the encoder and both verification stages. It predicts reconstruction weights and residuals on the stride-4 grid, which has one cell per 16 output pixels. Both variants have 31.0M parameters (SemoDepth: 38.1M).

\begin{table}[!t]
\centering\small
\caption{\textbf{Lite stays within 1.6\% of the full model in MAE at 80~m and runs 1.8--3.2 times as fast in BF16.} Parameters (Par., millions), forward latency (ms) and peak GPU memory (MiB) on one RTX~4090 at batch size 1. MAE (mm) at 80~m is from Table~\ref{tab:main}, measured separately. For each dataset and column, the best result is \textbf{bold} and the second best is \underline{underlined}.}
\label{tab:lite}
\small\setlength{\tabcolsep}{2pt}
\begin{tabular*}{\linewidth}{@{\extracolsep{\fill}}lrrrrrr@{}}
\toprule
 & & &\multicolumn{2}{c}{FP32}&\multicolumn{2}{c}{BF16}\\
Model & Par. & MAE & ms & MiB & ms & MiB\\
\midrule
\multicolumn{7}{@{}l}{\emph{nuScenes}}\\
JustDepth & \textbf{16.1} & 1800.6 & \textbf{9.16} & \textbf{360} & \textbf{9.37} & \textbf{397}\\
SemoDepth & 38.1 & 1284.6 & 33.88 & 1723 & \underline{22.50} & 1743\\
\method{} & \underline{31.0} & \textbf{862.5} & 93.07 & 2269 & 73.28 & 2278\\
\method{}-Lite & \underline{31.0} & \underline{876.2} & \underline{30.61} & \underline{692} & 22.74 & \underline{666}\\
\midrule
\multicolumn{7}{@{}l}{\emph{ZJU}}\\
JustDepth & \textbf{16.1} & 1198.5 & \textbf{5.75} & \textbf{145} & \textbf{7.61} & \textbf{178}\\
SemoDepth & 38.1 & 1137.2 & 20.48 & 795 & 16.65 & 709\\
\method{} & \underline{31.0} & \underline{1026.2} & 25.37 & 702 & 20.10 & 749\\
\method{}-Lite & \underline{31.0} & \textbf{1020.2} & \underline{13.14} & \underline{282} & \underline{11.23} & \underline{319}\\
\midrule
\multicolumn{7}{@{}l}{\emph{VoD}}\\
JustDepth & \textbf{16.1} & 2825.3 & \textbf{8.08} & \textbf{309} & \textbf{8.99} & \textbf{345}\\
SemoDepth & 38.1 & 2741.4 & 32.36 & 1442 & 21.74 & 1470\\
\method{} & \underline{31.0} & \textbf{2568.8} & 75.82 & 1878 & 59.98 & 1898\\
\method{}-Lite & \underline{31.0} & \underline{2581.0} & \underline{25.30} & \underline{590} & \underline{19.13} & \underline{580}\\
\bottomrule
\end{tabular*}
\end{table}

\paragraph{Computation and latency.}
Predicting residuals and weights at stride 4 cuts reconstruction-head multiply--accumulate operations by 86.2\%. Table~\ref{tab:lite} reports two rounds of 300 synchronized forward passes after 50 warm-ups, excluding preprocessing (Appendix~\ref{app:efficiency}). In BF16, Lite is 1.8--3.2 times as fast as the full model with less than 1.6\% change in MAE at 80~m.

\paragraph{Comparison with SemoDepth.}
Relative to SemoDepth, Lite reduces MAE at 80~m by 31.8\%, 10.3\% and 5.9\% on nuScenes, ZJU and VoD. Its BF16 latency is similar on nuScenes and lower on ZJU and VoD, with 55--62\% less peak memory. In single precision (FP32), it runs faster on all three datasets.

\subsection{Qualitative Comparison with SemoDepth}
\label{sec:qualitative}
We pair predictions from \method{} and SemoDepth~\cite{semo} by frame ID across all 12,213 evaluation frames (Table~\ref{tab:main}). At 80~m, \method{} lowers MAE on 93.5\% of nuScenes frames, 91.1\% of ZJU frames and 77.2\% of VoD frames. Both errors decrease on 82.8\%, 81.2\% and 59.1\% of frames, respectively. Figure~\ref{fig:qualitative} shows three such examples per dataset.

\paragraph{Surfaces at different distances.}
In the first nuScenes example, SemoDepth predicts alternating depth bands across the side of a nearby truck. \method{} assigns a more uniform depth to the panel and reduces MAE in the box from 8.95 to 0.30~m. In the rain scene (row~2), SemoDepth places the right-hand wall at several depths. MAE in this region is 15.46~m for SemoDepth and 0.93~m for \method{}. At night (row~3), MAE in the left box falls from 11.75 to 2.61~m.

\paragraph{Local errors.}
In row~6, the bright patch on the trail is an overestimate by SemoDepth. Within the box, MAE drops from 5.28 to 2.49~m. In the last VoD example (row~9), MAE falls from 3.32 to 2.64~m in the left box and from 15.76 to 6.46~m in the right box. Over the whole frame it falls from 2.39 to 1.54~m.

%% file: sections/05_discussion.tex
\section{Conclusion and Discussion}
\label{sec:discussion}
We propose \method{}, which represents depth as a belief at each pixel and lets radar revise that belief at two scales. With matched backbones and training, this use of radar lowers MAE at 80~m by 4.0--9.9\% on three datasets where raster fusion of the same scans in the decoder barely changes it. Both variants have lower MAE than every compared method. At 80~m, \method{} lowers MAE on nuScenes by 32.9\% relative to SemoDepth, and Lite changes MAE by less than 1.6\% while running 1.8--3.2 times as fast as the full model. The results suggest two broader lessons.

\paragraph{Accuracy alone does not show how radar is used.}
A radar scan tells us both which ranges were measured and where each was measured. Shuffling ranges across fixed locations preserves the first piece of information and removes the second. It hardly changes the accuracy of SemoDepth, even though this model has the lowest MAE among the external methods on nuScenes and ZJU (Table~\ref{tab:main}). In \method{}, the dependence appears in the depth decision itself. Within a column, the same measured depth typically gains more support at the row that agrees with it (Fig.~\ref{fig:paired}), and allowing the correction to vary between rows reduces both MAE and RMSE on all three datasets (Table~\ref{tab:fusion}). These tests link where each range was measured to the hypotheses the decoder favors and to the accuracy of its predictions.

\paragraph{An intermediate belief keeps alternatives open.}
A point estimate can conceal that a coarse cell covers two surfaces. On VoD, matching the mean log depth preserves this estimate, yet the correct hypothesis more often leaves the top candidates, and training with full belief transfer lowers MAE by 4.0\% (Table~\ref{tab:ablation}). On 96 ZJU frames, a Depth Anything~3~\cite{da3} prior improves the initial estimate but raises the final MAE of the frozen decoder (Table~\ref{tab:oracle}). An intermediate belief is thus valuable for the hypotheses it preserves for later refinement. Because it is explicit, it may also serve tasks that need several depth hypotheses, such as accumulating evidence over time.

%% file: sections/06_conclusion.tex
\paragraph{Limitations and outlook.}
\method{} assumes that radar and image are calibrated and correspond. Our matched comparisons use one training seed, the comparison of belief transfer covers only VoD, and on nuScenes the same validation split serves for checkpoint selection and reporting, with the same ranking by MAE at the final epoch (Appendix~\ref{app:selection}). Adjacent pixels across a roofline can lie tens of meters apart in depth. A finer verifier that both revises candidate depths and locates the surface boundary could sharpen this transition (Appendix~\ref{app:surfaces}).

%% file: sections/06_endmatter.tex
\section*{Acknowledgments}
This work was supported by JST SPRING, Japan Grant Number JPMJSP2123.
We thank the dataset providers and the authors of JustDepth, SemoDepth, RadarNet and Sparse Beats Dense for sharing their data and code.
We used ChatGPT to assist with literature review, manuscript revision, code development, and the analysis of experimental results.

\section*{Code and Data Availability}
The code for both models is available at \url{https://github.com/YanzhangRen/VeroDepth}.
The data are available from \href{https://www.nuscenes.org/nuscenes}{nuScenes}~\cite{nuscenes}, \href{https://github.com/MMOCKING/RadarCam-Depth}{ZJU-4DRadarCam}~\cite{radarcam} and \href{https://github.com/tudelft-iv/view-of-delft-dataset}{View-of-Delft}~\cite{vod} under the terms of each provider.

%% file: sections/07_appendix.tex
\appendix
\numberwithin{equation}{section}
\makeatletter
\renewcommand\section{\@startsection{section}{1}{\z@}%
  {-2.4ex plus -.45ex minus -.2ex}{1.1ex plus .15ex}%
  {\normalfont\Large\bfseries\raggedright\hyphenpenalty=10000\relax}}
\renewcommand\subsection{\@startsection{subsection}{2}{\z@}%
  {-1.85ex plus -.45ex minus -.2ex}{.85ex plus .1ex}%
  {\normalfont\large\bfseries\raggedright\hyphenpenalty=10000\relax}}
\makeatother
\setlength{\textfloatsep}{9pt plus 2pt minus 2pt}
\setlength{\intextsep}{9pt plus 2pt minus 2pt}
\setlength{\floatsep}{8pt plus 2pt minus 2pt}
\captionsetup{skip=5pt}

\pdfbookmark[1]{Appendix}{suppoverview}
\section*{Appendix}
{\small\noindent
\hyperref[app:implementation]{\textbf{A\quad Implementation details}} (Sec.~\ref{sec:method})\\
\hspace*{1.2em}\hyperref[app:network]{\ref*{app:network}\enspace Network architecture}\\
\hspace*{1.2em}\hyperref[app:grid]{\ref*{app:grid}\enspace Radar tokenization and grid construction}\\
\hspace*{1.2em}\hyperref[app:reconstruction]{\ref*{app:reconstruction}\enspace Belief verification and reconstruction}\\[2pt]
\hyperref[app:train]{\textbf{B\quad Training and evaluation protocols}} (Secs.~\ref{sec:experimental-setup}, \ref{sec:main-results} and~\ref{sec:lite})\\
\hspace*{1.2em}\hyperref[app:objectives]{\ref*{app:objectives}\enspace Supervision and training objectives}\\
\hspace*{1.2em}\hyperref[app:selection]{\ref*{app:selection}\enspace Optimization and checkpoint selection}\\
\hspace*{1.2em}\hyperref[app:baselines]{\ref*{app:baselines}\enspace Baseline implementation and evaluation}\\
\hspace*{1.2em}\hyperref[app:efficiency]{\ref*{app:efficiency}\enspace Training and inference efficiency}\\[2pt]
\hyperref[app:verification]{\textbf{C\quad Additional evidence for belief verification}} (Secs.~\ref{sec:verification} and~\ref{sec:ablations})\\
\hspace*{1.2em}\hyperref[app:gridcontrol]{\ref*{app:gridcontrol}\enspace Grid feature fusion versus belief verification}\\
\hspace*{1.2em}\hyperref[app:conditions]{\ref*{app:conditions}\enspace Gain from radar at night and in rain}\\
\hspace*{1.2em}\hyperref[app:responses]{\ref*{app:responses}\enspace Pixel-specific responses and hypothesis recovery}\\
\hspace*{1.2em}\hyperref[app:transfer]{\ref*{app:transfer}\enspace Full-distribution versus mean-only transfer}\\
\hspace*{1.2em}\hyperref[app:component]{\ref*{app:component}\enspace Radar access and cross-scale information transfer}\\[2pt]
\hyperref[app:sensitivity]{\textbf{D\quad Radar measurement sensitivity}} (Sec.~\ref{sec:radarcontent})\\
\hspace*{1.2em}\hyperref[app:protocol]{\ref*{app:protocol}\enspace Perturbation protocol}\\
\hspace*{1.2em}\hyperref[app:perturbation]{\ref*{app:perturbation}\enspace Absolute and relative errors}\\[2pt]
\hyperref[sec:diagnosis]{\textbf{E\quad Additional analyses}} (Sec.~\ref{sec:ablations})\\
\hspace*{1.2em}\hyperref[app:priors]{\ref*{app:priors}\enspace Belief initialization, interventions and depth priors}\\
\hspace*{1.2em}\hyperref[app:visual]{\ref*{app:visual}\enspace Visual features and long-range context}\\
\hspace*{1.2em}\hyperref[app:inittransfer]{\ref*{app:inittransfer}\enspace Cross-dataset initialization}\\
\hspace*{1.2em}\hyperref[sec:freq]{\ref*{sec:freq}\enspace Full-resolution residual analysis}\\[2pt]
\hyperref[app:surfaces]{\textbf{F\quad Depth discontinuities and remaining challenges}} (Sec.~\ref{sec:discussion})\\
\hspace*{1.2em}\hyperref[app:discontinuities]{\ref*{app:discontinuities}\enspace Error concentration near depth discontinuities}\\
\hspace*{1.2em}\hyperref[app:peaks]{\ref*{app:peaks}\enspace Coverage of competing depth hypotheses}\par}

\section{Implementation Details}\label{app:implementation}
This section specifies the network, the radar tokens and grids, and the readout of both variants.

\subsection{Network Architecture}\label{app:network}

\begin{figure*}[!t]
\centering
\includegraphics[width=\textwidth]{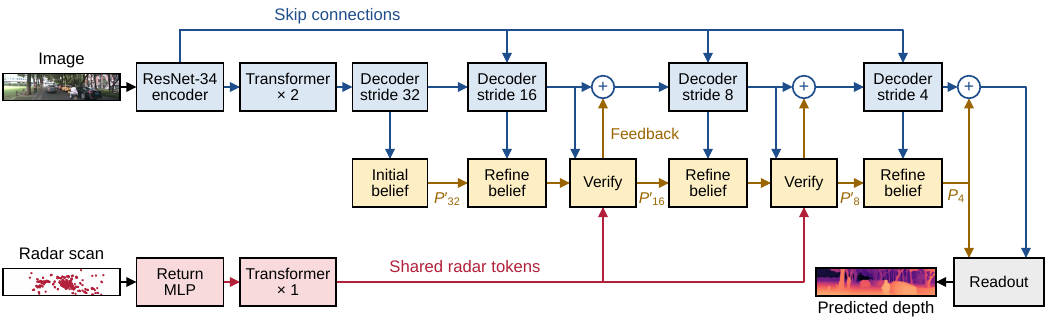}
\caption{\textbf{Complete pipeline.} At each finer stride, the decoder features refine the belief from the previous scale (Eq.~\eqref{eq:propagate}). At strides 16 and 8, each verifier revises the refined belief using the decoder features and the shared radar tokens (Eq.~\eqref{eq:update}), and the decoder includes axial attention. The resulting belief feeds back into the decoder features (Eq.~\eqref{eq:feedback}). The readout follows Eq.~\eqref{eq:readout} in the full model, which also uses the image and encoder features at stride 2, and Eq.~\eqref{eq:lite} in Lite.}
\label{fig:pipeline}
\end{figure*}

\paragraph{Image stream.} Figure~\ref{fig:pipeline} shows the main paths between the image, the belief and the radar tokens. Calibrated camera-ray Fourier features condition the visual features at multiple resolutions. The verification stages operate on separate grids with independent learned parameters and share the contextual radar tokens. The depth candidates are identical across scales.

The ImageNet-pretrained ResNet-34 has 3, 4, 6 and 3 residual blocks at strides 4, 8, 16 and 32, with 64, 128, 256 and 512 channels, respectively. At stride 32, pointwise projections map the 512 channels to 256 and back around two pre-normalized Transformer layers, each with eight heads and a 512-dimensional feed-forward network.

The decoder uses 256, 256, 160 and 128 channels at strides 32, 16, 8 and 4. Each block applies a convolution followed by a residual block. At strides 16 and 8, one axial block per scale applies four-head attention along columns and then rows. The full decoder continues with 64 channels at stride 2 and 48 at full resolution. Lite branches at stride 4 (Eq.~\eqref{eq:lite}).

\subsection{Radar Tokenization and Grid Construction}\label{app:grid}

\paragraph{Return selection.}
On nuScenes, we retain the nearest positive depth at each projected pixel and clip at 120~m for evaluation. ZJU uses the nonzero pixels of the cropped radar depth map. We enumerate both maps in row-major order. On VoD, we retain separate returns at the same pixel and sort by row, then column, then depth. For a list of $N>512$ returns, we keep indices $\lfloor j(N-1)/511\rfloor$ for $j=0,\ldots,511$. We mask padding in shorter lists. Tokenization requires finite coordinates and $0.5<Z_i\leq120$~m.

\paragraph{Radar tokenization and splatting.}
Each valid return is described by normalized log depth $\tilde{\ell}_i=2\log(Z_i/Z_{\min})/S-1$, horizontal ray coordinate $x_i=(u_i-c_x)/f_x$, and local support
\begin{equation}
 n_i=\log\!\left(1+\sum_{j\ne i}\mathbf{1}[\mathcal{C}_{ij}]\right),
\end{equation}
where $\mathcal{C}_{ij}$ holds when $|x_i-x_j|\min(Z_i,Z_j)<2$ m and $|\log(Z_i/Z_j)|<0.05$ for valid returns. The statistic describes neighboring measurements with compatible depth and horizontal position and is not a point-level confidence label. These three scalars and 16 sinusoidal components of $\tilde{\ell}_i$ and $x_i$ (four frequencies per coordinate) are mapped to a 128-dimensional token by an MLP. A single four-head Transformer layer with a 256-dimensional feed-forward network processes a learned class token and the return tokens together, masking invalid returns. We retain only the return tokens $\mathbf{t}_i$. Neither $v_i$ nor any externally predicted depth enters them.

For a grid of width $W_s$, each return has continuous grid coordinates
\begin{align}
 \xi_i&=(u_i+1/2)\frac{W_s}{W}-\frac12,\\
 \zeta_i&=\frac{B\log(Z_i/Z_{\min})}{S}-\frac12.
 \label{eq:gridcoord}
\end{align}
The half-cell offsets align the input pixel centers and logarithmic bin centers with the grid. Defining $\tau(a)=\max(0,1-|a|)$, bilinear splatting assigns the weight $w_i(k,u)=\tau(k-\zeta_i)\tau(u-\xi_i)$ to the neighboring cells. Equation~\eqref{eq:splat} includes only valid contributions within the grid, and $\psi$ projects each token to 64 channels. The feature sum is not normalized by the soft count.

\paragraph{Visual support.} For a cell at row $v$, $v^{\mathrm{im}}=(v+1/2)H/H_s-1/2$. In Eq.~\eqref{eq:mass}, $\rho(v,u)=\sigma(h_\rho(F(v,u)))$ and $a(y)=\sigma(g_h(y))$, where $h_\rho$ is a pointwise projection and $g_h$ linearly interpolates 21 learned knots over $[-8,6]$ m with boundary clamping. Both weights are learned through final depth supervision, not as calibrated visibility or detection probabilities. In Eq.~\eqref{eq:lift}, $\phi$ projects features to 64 channels and $\varepsilon_{O}=10^{-3}$.

\subsection{Belief Verification and Reconstruction}\label{app:reconstruction}

\paragraph{Grid comparator.} The geometry channels $C$ in Eq.~\eqref{eq:gridinput} comprise the normalized log-depth center, horizontal camera azimuth $\arctan((u^{\mathrm{im}}-c_x)/f_x)$, and log angular cell-size proxy $\log(W/(W_s f_x))$, where $u^{\mathrm{im}}=(u+1/2)W/W_s-1/2$. The comparator uses a $3\times3$ stem and four 64-channel residual blocks with depth--column dilations $(1,1),(2,1),(4,1),(1,2)$. The projections $h_b,\mathbf{W}_q,\mathbf{W}_k$ in Eq.~\eqref{eq:correction}, $h_s$ in Eq.~\eqref{eq:propagate}, and $\mathcal{H}_s$ in Eq.~\eqref{eq:feedback} are pointwise learned maps. Each verification stage has its own zero-initialized correction gate. We also initialize the weights and biases of the visual corrections $h_s$ and feedback projections $\mathcal{H}_s$ at strides 16, 8 and 4 to zero.

\paragraph{Continuous reconstruction.} The residual head predicts a normalized log-depth residual $r_n$, converted to the log-depth residual in Eq.~\eqref{eq:readout} by $r=Sr_n/2$. It is not restricted to high-frequency corrections. The exponentiated expected log depth is a geometric rather than arithmetic mean in metric space.

\paragraph{Lite training output.}
Before clipping, Lite predicts
\begin{equation}
 A_{\mathrm{Lite}}(p)=\frac{2}{S}\big(\hat{\ell}(p)-\ell_{\min}\big)-1 .
 \label{eq:lite-normalized}
\end{equation}
The weights in Eq.~\eqref{eq:lite} sum to one, so this equals convex upsampling of the sum of the normalized stride-4 expectation and $r_4$. We replicate boundary values for the $3\times3$ neighborhood.

\section{Training and Evaluation Protocols}\label{app:train}
This section gives the training targets and losses, the optimization settings, the baseline protocols and the timing setup.

\subsection{Supervision and Training Objectives}\label{app:objectives}

\paragraph{Training targets.}
We use a reference map $D^*$ and a single-scan LiDAR map $D^{\mathrm{sp}}$. On nuScenes, $D^*$ is the cleaned 160-sweep LiDAR accumulation provided by the SemoDepth pipeline~\cite{semo}. The sparse map uses only the current LiDAR sweep. On ZJU, we use the interpolated training depth map for $D^*$ and the original sparse LiDAR projection for $D^{\mathrm{sp}}$, cropping both to rows 240 through 539 (zero-based). On VoD, we project the current LiDAR scan with the per-frame calibration and use the nearest depth per pixel in the lower image crop for both maps. We evaluate against single-scan labels on all three datasets (Sec.~\ref{sec:experimental-setup}). The radar input is always a single scan.

\paragraph{Loss definitions.}
Let $\Omega$ and $\Omega_{\mathrm{sp}}$ denote the valid pixels of $D^*$ and $D^{\mathrm{sp}}$, respectively, with depths strictly between $Z_{\min}$ and $Z_{\max}$. Define $g(z)=2\log(z/Z_{\min})/S-1$ for valid depths, and let $A=2(\up(\bar{\ell}_4)-\ell_{\min})/S-1+r_n$ denote the normalized log-depth prediction before clipping. This is the quantity supervised in log space. For Lite, $A$ is given by Eq.~\eqref{eq:lite-normalized}. We use the depth objective inherited from SemoDepth~\cite{semo}, with additional single-scan terms. For compactness, $\langle\cdot\rangle_{\Omega}$ denotes the mean over valid pixels of the effective batch (zero for an empty set). The primary errors are
\begin{align}
 \mathcal{L}_{\log}&=\langle |A-g(D^{\mathrm{sp}})|\rangle_{\Omega_{\mathrm{sp}}},\\
 \mathcal{L}_h&=Z_{\max}^{-1}\langle H_5(\hat{D}-D^*)\rangle_\Omega,\\
 \mathcal{L}_s&=Z_{\max}^{-1}\langle |\hat{D}-D^{\mathrm{sp}}|\rangle_{\Omega_{\mathrm{sp}}}.
\end{align}
Here $H_5$ is the Huber penalty with transition at 5 m. The log-depth term falls back to reference labels if no single-scan labels are available. To constrain local relative geometry, we use finite differences $\nabla_x,\nabla_y$ between adjacent pixels:
\begin{equation}
 \mathcal{L}_g=\sum_{a\in\{x,y\}}
 \langle |\nabla_a A-\nabla_a g(D^*)|\rangle_{\Omega_a},
\end{equation}
where $\Omega_a$ includes only adjacent pairs with two valid reference labels, so unobserved pixels do not enter this loss. The log-domain gradient compares local depth ratios rather than absolute distances. For the objective in Eq.~\eqref{eq:loss}, the term $\mathcal{L}_r$ averages the single-scan RMSE over valid frames, clipping predictions to $[Z_{\min},80]$ m and using reference depths in $(0,80]$ m. Specifically, for the set $\mathcal{B}_{80}$ of frames with at least one valid sparse label in $(0,80]$ m, we use
\begin{equation}
 \begin{aligned}
 e_i&=\clip(\hat{D}_i,Z_{\min},80)-D_i^{\mathrm{sp}},\\
 \mathcal{L}_r&=\frac{\sum_{i\in\mathcal{B}_{80}}\sqrt{\langle e_i^2\rangle_{\Omega_{i,80}}+10^{-4}}}{10|\mathcal{B}_{80}|}.
 \end{aligned}
\end{equation}
where $\Omega_{i,80}$ is the corresponding valid sparse-label set in frame $i$. The term is zero if $\mathcal{B}_{80}$ is empty. The auxiliary term $\mathcal{L}_{\mathrm{aux}}$ is the same normalized log-depth $\ell_1$ error on single-scan labels as in $\mathcal{L}_{\log}$, but reduced within each microbatch and weighted by its fraction of frames. Table~\ref{tab:train} gives $\lambda_s$ and $\lambda_r$.

\subsection{Optimization and Checkpoint Selection}\label{app:selection}

\paragraph{Optimization.}
Both decoders share optimization settings (Table~\ref{tab:train}). The learning rate increases linearly from 10\% of its peak during warmup and then follows a cosine schedule toward 1\% of the peak over the configured budget. We apply horizontal flips with probability 0.5. We evaluate the EMA weights after each epoch. On nuScenes, both runs stop after epoch~17 for a matched training window and keep the original 50-epoch cosine schedule.

\paragraph{Checkpoint selection.}
The main comparisons and retrained ablations use seed~0. We select checkpoints by validation MAE at 80~m. In the order nuScenes, ZJU and VoD, the selected epochs are 11, 50 and 18 for the full model and 14, 50 and 16 for Lite. On nuScenes, the reported validation set also serves for selection. On ZJU, training logs include test metrics at each epoch, but checkpoint selection uses validation MAE alone, which gives epoch~50 for both variants.

We also train the full model with a second seed on ZJU and VoD. Its MAE/RMSE is 1014.2/2907.8~mm on the ZJU test set and 2505.1/5849.4~mm on the VoD validation set, compared with 1026.2/2908.9 and 2460.1/5889.8~mm for seed~0.

On nuScenes, the ranking by MAE is the same at the final epoch as at the selected epochs. Final-epoch MAE is 873.0~mm for \method{}, 879.1 for grid feature fusion, 880.5 for Lite, 895.0 for column-wise verification, 970.4 for raster fusion and 977.2 for the camera-only model. \method{} remains 32.0\% below SemoDepth. At this epoch, grid feature fusion has lower RMSE than \method{} (3129.9 versus 3150.1~mm).

On VoD, Table~\ref{tab:main} uses the official test split. Table~\ref{tab:fusion} reports VoD test errors, while the retraining curves and frozen-model diagnostics use validation frames.

\subsection{Baseline Implementation and Evaluation}\label{app:baselines}

\paragraph{Baseline evaluation.}
On nuScenes and ZJU, we evaluate JustDepth~\cite{justdepth} and SemoDepth~\cite{semo} using the released weights and each method's radar preprocessing. On nuScenes, we do the same for Singh et al.~\cite{radarnet} and Li et al.~\cite{sbd}. We score predictions on the same frames, pixels, and depth targets as \method{}. The nuScenes training splits of JustDepth, SemoDepth and Singh et al.\ do not overlap our validation frames or scenes, and Li et al.\ report training on the 700 training scenes. We evaluate JustDepth on these 5,869 frames instead of its separate 6,008-frame test split. On ZJU, JustDepth receives the full $704\times1280$ image and so has additional context outside the $300\times1280$ evaluation crop. On these two datasets, we use FP32 for the baselines and BF16 for \method{}.

\paragraph{Published results.}
For TacoDepth~\cite{taco}, we list the variant without monocular depth input. TacoDepth and GET-UP~\cite{getup} use 700, 150 and 150 nuScenes scenes for training, validation and testing, so their published nuScenes results may not refer to our 5,869 validation frames. The ZJU results of Singh et al.\ in Table~\ref{tab:main} are those reported by TacoDepth~\cite{taco}. The ZJU results of Li et al.\ and GET-UP and the VoD results of all three methods come from POLAR~\cite{polar}, because the original papers do not evaluate on these datasets. POLAR reports a lower ZJU MAE at 80~m for Singh et al.\ (1578.4~mm) than TacoDepth (1979.5~mm), so the ZJU rows of Singh et al.\ and those taken from POLAR are not directly comparable. POLAR does not state how many VoD test frames it uses.

\paragraph{Baseline training on VoD.}
We train JustDepth, SemoDepth and \method{} with single-scan LiDAR supervision because VoD lacks dense depth annotations. All three use the same early stopping rule, with a minimum of 15 epochs and a patience of five epochs. We select checkpoints by validation MAE at 80~m and evaluate each baseline once on the official test frames of VoD.

JustDepth achieves its lowest validation MAE (2938.4~mm) at epoch~17. Training stops at epoch~22, when the learning rate is still near $10^{-3}$ under the original 200-epoch cosine schedule. JustDepth may therefore benefit from longer training, and its results hold under the shared stopping rule. Because it requires input sizes that are multiples of 32, we train and score it on the central 1920 of 1936 columns, which contain 99.4\% of the labeled test pixels.

For SemoDepth, we follow the official architecture and training recipe using the same splits, crop and depth targets as \method{}. Validation MAE reaches its minimum (2749.5~mm) at epoch~14, and training stops at epoch~19.

\paragraph{Other metrics on VoD.}
On the VoD test set at 80~m, \method{} also improves on the retrained SemoDepth in metrics that weight near and far errors differently. The MAE of inverse depth falls from 13.31 to 12.20~$\mathrm{km}^{-1}$, its RMSE from 26.05 to 24.73~$\mathrm{km}^{-1}$, and the absolute relative error from 0.167 to 0.158. Threshold accuracy $\delta_1$, the fraction of pixels whose ratio to the reference depth is within 1.25, rises from 0.829 to 0.852.

\subsection{Training and Inference Efficiency}\label{app:efficiency}

\begin{table}[!ht]
\centering\footnotesize\setlength{\tabcolsep}{3pt}
\caption{\textbf{Training hyperparameters.} Epochs are configured budgets. The nuScenes runs end at epoch~17, and VoD stops early.}
\label{tab:train}
\begin{tabular}{lrrr}
\toprule
Setting & nuScenes & ZJU & VoD\\
\midrule
Effective batch & 12 & 16 & 16\\
Microbatch $\times$ accum. & $3\times4$ & $8\times2$ & $4\times4$\\
Encoder LR & $10^{-4}$ & $7.5\times10^{-5}$ & $7.5\times10^{-5}$\\
Other LR & $10^{-4}$ & $1.5\times10^{-4}$ & $1.5\times10^{-4}$\\
Warmup steps & 200 & 300 & 300\\
Configured epochs & 50 & 50 & 40\\
Weight decay & $10^{-4}$ & $10^{-4}$ & $10^{-4}$\\
EMA decay & 0.999 & 0.999 & 0.999\\
Log $\ell_1$ / Huber & 1 / 1 & 1 / 1 & 1 / 1\\
Gradient loss & 0.5 & 0.5 & 0.5\\
Single-scan $\ell_1$ & 2 & 12 & 1\\
Single-scan frame RMSE & 0.042 & 0.25 & 0\\
Auxiliary log-depth $\ell_1$ & 0.5 & 0.5 & 0.5\\
\bottomrule
\end{tabular}
\end{table}

\begin{table}[!ht]
\centering
\caption{\textbf{Training progress and cost for seed 0.} Near is the first epoch within 1\% of the run's minimum validation MAE at 80~m. Best and Last denote the selected and final epochs. We report median training minutes per epoch and total hours through Last.}
\label{tab:trainingcost}
\small\setlength{\tabcolsep}{2pt}
\begin{tabular*}{\linewidth}{@{\extracolsep{\fill}}llrrrrr@{}}
\toprule
Dataset & Model & Near & Best & Last & Min/ep. & Hours\\
\midrule
nuScenes & Full & 10 & 11 & 17 & 58.8 & 16.7\\
 & Lite & 10 & 14 & 17 & \textbf{24.6} & \textbf{7.0}\\
\midrule
ZJU & Full & 36 & 50 & 50 & 13.8 & 11.5\\
 & Lite & 36 & 50 & 50 & \textbf{7.2} & \textbf{6.0}\\
\midrule
VoD & Full & 14 & 18 & 23 & 9.1 & 3.5\\
 & Lite & 12 & 16 & 21 & \textbf{3.9} & \textbf{1.4}\\
\bottomrule
\end{tabular*}
\end{table}

\paragraph{Training cost.}
Table~\ref{tab:trainingcost} uses the elapsed time from each epoch's start to the start of validation and excludes evaluation and time between processes. The runs use one RTX~4090 each on two workstations. The 1\% threshold is a retrospective summary, separate from checkpoint selection and stopping.

Lite reduces median training time per epoch by 58\% on nuScenes, 48\% on ZJU and 57\% on VoD. Both models first reach the 1\% threshold at epoch~10 on nuScenes and epoch~36 on ZJU. Both continue to improve on ZJU, reaching their lowest recorded MAE at the final epoch. On VoD, Lite reaches the threshold two epochs earlier than the full model, relative to its own higher minimum (2511.9 versus 2460.1~mm).

\paragraph{Runtime protocol.}
For Table~\ref{tab:lite}, we use the evaluation crops and nonempty scans averaging 97, 393 and 259 returns on nuScenes, ZJU and VoD. JustDepth requires multiples of 32. We reconstruct its inputs from the shared images and returns and center-crop to $896\times1600$, $288\times1280$ and $608\times1920$, respectively. Padding changes latency by under 0.6~ms. These inputs differ from its native pipeline. Parameter counts are 31.0M for both \method{} variants, 16.1M for JustDepth and 38.1M for SemoDepth. The accuracy results of these baselines use FP32, and we do not evaluate their BF16 accuracy.

\section{Additional Evidence for Belief Verification}\label{app:verification}
This section compares \method{} with a control that fuses features on the same grid, reports the gain from radar at night and in rain, documents the diagnostics of Sec.~\ref{sec:verification}, and traces how radar information passes between stages.

\subsection{Grid Feature Fusion versus Belief Verification}\label{app:gridcontrol}

\paragraph{Fusion controls.}
The variants in Table~\ref{tab:fusion} share the pretrained ResNet-34, octave ray encoding, Transformer, axial attention, decoder, data augmentation, optimizer, learning rate schedule, training budget and validation-based checkpoint selection within each dataset. We train the camera-only model without radar. Raster fusion injects projected radar features into the decoder at strides 16 and 8. For the camera-only and raster models, we select epochs 12 and 11 of 17 on nuScenes, epoch~50 for both on ZJU, and epochs 23 and 21 on VoD, respectively. For column-wise verification, validation MAE selects the EMA weights at epochs 12, 50 and 20 on nuScenes, ZJU and VoD. At 50 and 70~m on the VoD test set, this variant obtains MAE/RMSE of 2233.8/4943.2 and 2629.1/6081.6~mm, respectively. For the paired comparison at 80~m, we align the two runs by frame identifier and count frames with strictly lower MAE for \method{}.

The effect of a raster depends on where it enters the network. An earlier design adds the raster to the encoder skip features at strides 4 and 8. On nuScenes, trained for 15 epochs, it obtains MAE/RMSE of 899.9/3160.2~mm. This MAE is 6.0\% below that of the camera-only model and 4.3\% above that of \method{}, and shuffling ranges raises it by 7.2\%.

\paragraph{Grid feature fusion.}
At strides 16 and 8, the control retains the radar tokens, visual support, grid comparator and pixel-specific scores in Eq.~\eqref{eq:correction}. It uses $P^{\prime}$ in Eq.~\eqref{eq:update} as attention weights to pool $\sum_k P^{\prime}(k,v,u)G(k,u)$ at each pixel. A learned pointwise projection adds the pooled features to the decoder. The explicit path and feedback carry the normalized prior without the grid correction. Radar can still affect later beliefs through features. Under the protocol of Table~\ref{tab:fusion}, validation selects epochs 15, 50 and 17 on nuScenes, ZJU and VoD.

\paragraph{Two comparisons.}
The two controls isolate different parts of verification. Column-wise verification updates the belief without a pixel query. Grid feature fusion queries the grid per pixel but updates features. Relative to grid feature fusion, \method{} reduces MAE by 9.6, 14.2 and 148.2~mm on nuScenes, ZJU and VoD and lowers RMSE on all three datasets (Table~\ref{tab:fusion}). On nuScenes, resampling whole scenes gives a 95\% interval of $[-2.8, 23.9]$~mm for the MAE difference.

\paragraph{Paired comparisons on VoD.}
For Table~\ref{tab:fusion}, we match the 2,247 VoD test frame IDs and valid pixel counts at 80~m. We split consecutive IDs into 25 blocks of at most 100 frames, starting a new block at each gap. We resample 25 blocks with replacement 10,000 times and take the 2.5th and 97.5th percentiles of the frame-weighted mean difference. These intervals describe test sampling variability for fixed seed-0 models. The VoD MAE difference between raster fusion and the camera-only model is $-1.6$~mm (95\% interval $[-28.5, 29.3]$). Relative to column-wise verification, MAE falls on 2,420 of 4,097 ZJU frames and 1,976 of 2,247 VoD frames.

\subsection{Gain from Radar at Night and in Rain}\label{app:conditions}

\begin{table}[!ht]
\centering
\caption{\textbf{On nuScenes, radar lowers MAE by day, at night and in rain.} MAE (mm) at 80~m on the validation frames of each condition. Gain is the MAE reduction of \method{} relative to the camera-only model. Bold marks the lowest MAE per row.}
\label{tab:conditions}
\small\setlength{\tabcolsep}{1.5pt}
\begin{tabular*}{\linewidth}{@{\extracolsep{\fill}}lrrrrr@{}}
\toprule
Condition & Frames & SemoDepth & Camera & \method{} & Gain (\%)\\
\midrule
All & 5,869 & 1284.6 & 957.3 & \textbf{862.5} & 9.9\\
\midrule
Day & 5,282 & 1177.0 & 881.6 & \textbf{799.9} & 9.3\\
Night & 587 & 2252.0 & 1638.5 & \textbf{1425.8} & 13.0\\
\midrule
Dry & 4,808 & 1196.9 & 884.5 & \textbf{804.2} & 9.1\\
Rain & 1,061 & 1681.7 & 1287.2 & \textbf{1126.8} & 12.5\\
\bottomrule
\end{tabular*}
\end{table}

We split the nuScenes validation frames by the words ``night'' and ``rain'' in the official scene descriptions, which gives 15 night scenes and 27 rain scenes out of 150, with three in both groups. The models are those of Tables~\ref{tab:main} and~\ref{tab:fusion}. Radar verification lowers MAE in every condition, with the largest gains at night and in rain (Table~\ref{tab:conditions}). Resampling whole scenes gives 95\% intervals of 8.6--16.9\% at night and 8.0--16.6\% in rain, which overlap those by day (7.1--11.5\%) and in dry scenes (7.0--11.3\%). At night, \method{} has 36.7\% lower MAE than SemoDepth.

\subsection{Pixel-Specific Responses and Hypothesis Recovery}\label{app:responses}

\paragraph{Same-column pairing.}
For Fig.~\ref{fig:paired}, we use frozen seed-0 checkpoints and 64 evenly spaced validation frames per dataset. At each stride we assign labeled pixels to their nearest decoder cell and take the median LiDAR depth in each occupied cell. For a radar return of depth $z_r$ in $(0.5,80]$~m, we use its nearest grid column. We choose the row minimizing $|\log(d^*/z_r)|$, requiring a value at most 0.05. We pair it with the spatially closest row in the column whose absolute log difference is at least 0.20 and skip returns without a pair. Both scores use the same two depth bins. We average within frames, then across frames. At strides 16 and 8 this yields 2,441 and 2,137 pairs for nuScenes, 18,309 and 20,183 for ZJU, and 11,369 and 11,586 for VoD. ZJU uses CPU FP32. On eight frames each from nuScenes and VoD, CPU FP32 and GPU BF16 agree on pair selection and differ by at most 0.004 in frame means. The test measures differential scoring within a column. Compatibility is a depth-based proxy for association, and the score includes visual context.

\paragraph{Hypothesis recovery.}
We rank each reference bin by one plus the number of bins with strictly greater probability. Recovery divides the count of miss-to-hit transitions by pre-update misses. Retention divides hit-to-hit transitions by pre-update hits. Table~\ref{tab:recovery} pools 714,188 nuScenes, 11,342,142 ZJU and 3,001,117 VoD labeled pixels. Seed~0 is used throughout the main diagnostics. The final errors in the last two columns are pixel means of absolute errors from the full decoder on the specified subsets, distinct from the frame means in Table~\ref{tab:main}.

\paragraph{Intermediate predictions.}
We freeze the validation-selected model for each dataset and sample 256 evenly spaced validation frames. At each LiDAR pixel with depth in $(0,80]$~m, we bilinearly sample the 128 probabilities before and after each verification. For reference bin $k^*$, the local mass is $\sum_{|k-k^*|\leq 2}P(k)$ over valid bins. The corresponding depth is $\exp(\sum_k P(k)\ell_k)$ clipped to $[0.5,80]$~m. We average each quantity first within a frame and then across frames. A frame improves if its post-update MAE is strictly lower. Table~\ref{tab:stages} includes a second trained VoD model as a check on the direction of the changes. The within-stage comparisons include all operations of the verifier. They do not isolate the radar input or estimate the effect of removing a stage and retraining. Each dataset uses its own weights, so the experiment measures consistency across datasets rather than zero-shot transfer.

\begin{table}[!ht]
\centering
\caption{\textbf{Both stages increase reference mass and lower belief MAE.} Mass gain is measured in percentage points (pp). MAE reduction is in mm. The last column counts frames with lower belief MAE out of 256. Seed~0 is used unless indicated.}
\label{tab:stages}
\small\setlength{\tabcolsep}{2pt}
\begin{tabular*}{\linewidth}{@{\extracolsep{\fill}}llrrr@{}}
\toprule
Dataset & Stride & Gain (pp) & Reduction & Frames\\
\midrule
nuScenes & 16 & 6.26 & 2122.3 & 254\\
         & 8  & 1.06 & 61.3 & 200\\
ZJU      & 16 & 8.51 & 698.9 & 256\\
         & 8  & 10.36 & 208.4 & 255\\
VoD      & 16 & 9.74 & 946.5 & 252\\
         & 8  & 7.16 & 463.2 & 238\\
\midrule
VoD (seed 1) & 16 & 11.86 & 1043.9 & 254\\
             & 8  & 3.91 & 311.1 & 232\\
\bottomrule
\end{tabular*}
\end{table}

\begin{figure}[!ht]
\centering
\includegraphics[width=\linewidth]{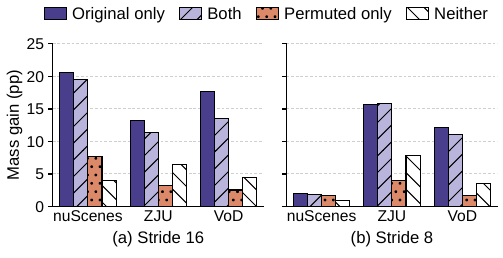}
\caption{\textbf{Reference mass gain by radar support.} Bars give the mean increase in percentage points over pixels grouped by whether a compatible return exists in the original or the permuted scan. The permutation changes only the grouping of pixels.}
\label{fig:radar-support}
\end{figure}

\paragraph{Grouping pixels by radar support.}
Figure~\ref{fig:radar-support} uses the same 256 evenly spaced validation frames per dataset as Fig.~\ref{fig:verification} (seed~0). For a labeled pixel at column $u$ and depth $d^*$, a projected return $(u_i,Z_i)$ is compatible if $Z_i|u_i-u|/f_x\leq 0.5$~m and $|\log(Z_i/d^*)|\leq 0.05$. We apply this criterion to the original returns and to a fixed within-frame permutation of their ranges. We permute depths with a PyTorch generator seeded by $17000+i$ for validation index $i$. The two masks give four groups. For each stride, we average the change in reference mass (within two bins of the reference) over labeled pixels in each group per frame, then weight all 256 frames equally. All four groups occur in every sampled frame. Permutation defines groups only and does not alter model inputs. These associations describe where updates occur and do not establish a physical correspondence or isolate a causal effect of radar.

\subsection{Full-Distribution versus Mean-Only Transfer}\label{app:transfer}

\paragraph{Mean-only transfer.}
At stride 16, let $R$ denote the distribution returned by the same verifier for the same image and incoming belief with all returns masked. The control replaces $P'_{16}$ only on the explicit path to stride 8. At each pixel, we use
\begin{equation}
 Q_k=\frac{R_k\exp(\lambda\ell_k)}{\sum_j R_j\exp(\lambda\ell_j)},\qquad
 \sum_k Q_k\ell_k=\sum_k P'_{16}(k)\ell_k .
\end{equation}
Here $\ell_k$ is the log depth of bin $k$. Bisection determines $\lambda$. Thus, for a fixed image, the explicit input to the next scale can vary with the radar scan only through one scalar. Equation~\eqref{eq:feedback} still uses $P'_{16}$. The control retains all trainable parameters and requires an additional evaluation of the first verifier. The maximum absolute discrepancy in normalized mean log depth is below $8\times10^{-7}$ on VoD validation.

For the transfer diagnostic in Sec.~\ref{sec:ablations}, we compare $P'_{16}$ and $Q$ within the trained mean-only model on 256 evenly spaced VoD validation frames. We use the top-16 criterion of Table~\ref{tab:recovery} and average hit rates across frames, giving each frame equal weight. The two point estimates both yield an MAE of 3629.9~mm at stride 16.

\paragraph{Training and selection.}
All three runs in Table~\ref{tab:ablation} use seed~0. Validation MAE selects epoch~20 for the column-shared model and epoch~18 for both other models. Figure~\ref{fig:training-controls} uses the 23 epochs completed by all three runs. We exclude a second run of the mean-only control, which stopped before completion. When we mask all returns at inference, the mean-only model still has 108.8~mm higher MAE than the full model. The 101.7~mm gap with radar measures the effect of training with different transfer rules. It cannot be attributed entirely to the extra radar information available at inference.

\subsection{Radar Access and Cross-Scale Information Transfer}\label{app:component}

\paragraph{Radar access.}
For Table~\ref{tab:access}, we sample 64 evenly spaced validation frames per dataset in FP32. Masking returns leaves both verifiers active. To skip the stride-8 update, we set its logit correction to zero while retaining prior normalization, feedback and downstream decoding. With all returns at stride 16, we repeat the full, masked and skipped stride-8 conditions on GPU. The original CPU and repeated GPU baselines differ by less than 0.02~mm per frame. We compute differences before rounding and resample 32 pairs of consecutive sampled frames 4,000 times. The 95\% percentile intervals for the MAE increase on skipping the update are $[4.7, 26.4]$, $[83.0, 95.7]$ and $[183.6, 285.5]$~mm on nuScenes, ZJU and VoD. On nuScenes, the RMSE change is inconclusive ($-23.3$~mm, $[-72.9, 25.0]$).

Masking stride-16 radar alone raises MAE by 261.8, 25.9 and 303.5~mm on nuScenes, ZJU and VoD. For the corresponding stride-8 intervention, the 95\% intervals are $[-1.38, 0.85]$, $[8.1, 11.6]$ and $[33.8, 50.7]$~mm. On VoD, permuting ranges within each frame and recomputing the stride-8 radar representation gives MAE/RMSE of 2466.3/5868.4~mm.

Even with direct radar masked at stride 8, the mean probability mass within two bins of the reference depth rises from 0.399 to 0.407 on nuScenes, 0.364 to 0.463 on ZJU and 0.270 to 0.338 on VoD. This comparison preserves both inherited features and beliefs, so it cannot separate their contributions.

On all 5,869 nuScenes validation frames, we resample 150 scenes 4,000 times. Masking stride-8 radar changes FP32 MAE by $-0.62$~mm (95\% interval $[-1.09, -0.15]$) and RMSE by $0.26$~mm ($[-1.32, 1.86]$). The frame-wise MAE change has little rank correlation with return count (Spearman $\rho=-0.047$). The full-input FP32 baseline (862.9~mm) differs slightly from the BF16 result in Table~\ref{tab:main}.

\paragraph{Partial observations.}
We randomly split each scan into two halves and average over both choices of half. On VoD, with the other stage receiving all returns, halving the stride-16 input increases MAE by 52.4~mm (95\% interval $[41.5, 65.7]$), compared with 12.4~mm ($[9.7, 15.3]$) at stride 8. Reusing one half at both stages costs 69.1~mm, close to the 65.5~mm cost of using complementary halves. On this VoD subset, MAE is lowest when both stages receive the full scan.

\paragraph{Paths into the second stage.}
On the 64 VoD validation frames in Table~\ref{tab:access}, we replay all eight combinations of three inputs from runs with and without radar, namely the explicit stride-16 belief, its feedback to the decoder, and the direct stride-8 radar input. Averaging the marginal MAE reduction over all six insertion orders allocates 330.9, 0.5 and 70.3~mm to these paths, respectively (401.7~mm in total). The last value averages over different first-stage inputs. The 42.3~mm gain in Table~\ref{tab:access} instead holds both first-stage paths at their radar-conditioned values. Mixed states can fall outside the training distribution. The small feedback share measures the change carried by that path on this sample, not its value in training.

\paragraph{Readout substitutions.}
For Table~\ref{tab:component}, we change one term at a time before clipping and exponentiation. With all returns removed in the second pass, replacing the belief term raises MAE on 5,766 of 5,869 nuScenes frames, 3,245 of 3,257 ZJU frames and 1,275 of 1,296 VoD frames. For the partial scan, we sample 256 evenly spaced validation frames per dataset and randomly retain half the returns in each frame. Both substitutions use the same subset. A second seed gives the same ordering on ZJU (5.5 vs.\ 0.1~mm) and VoD (74.1 vs.\ less than 0.1~mm). These paired changes measure sensitivity and need not sum to the effect of removing radar.

\section{Radar Measurement Sensitivity}\label{app:sensitivity}
This section specifies the perturbations of Sec.~\ref{sec:radarcontent} and reports absolute and relative errors.

\subsection{Perturbation Protocol}\label{app:protocol}

\paragraph{Paired perturbations.}
SemoDepth and \method{} receive identical perturbed returns before preprocessing. We check frame IDs and valid labels across runs. On eight frames per dataset, a hook confirms that the perturbed raster reaches the SemoDepth radar encoder.

\paragraph{Random streams.}
For zero-based validation index $i$ and dataset code $d$ (1 for nuScenes, 2 for ZJU, 3 for VoD), we initialize NumPy's \texttt{default\_rng} with a \texttt{SeedSequence} containing $(20261218,d,i,t)$. Stream $t=1$ permutes depths at fixed positions. Stream $t=2$ permutes the $N$ return indices once. For each retained fraction $p$, we select the first $\lfloor pN+0.5\rfloor$ indices and restore their original order. Stream $t=3$ draws one independent standard normal sample $\eta_i^{(j)}$ per return $j$. Both models reuse the same draws at every noise level, setting the depth to $\max(0.51,Z_j+\sigma\eta_i^{(j)})$ in meters. Full retention and zero noise reuse the clean run. Zero retention reuses the empty scan.

\paragraph{Scan replacement.}
We split the ordered validation indices into four contiguous parts with NumPy's \texttt{array\_split}, interleave the parts up to the length of the shortest, and append any remaining indices in ascending order. We form groups of four. If a single index remains, we move the preceding index into the final group to form a pair. Each frame receives the preceding scan in cyclic group order, never its own. We reproject each donor ray with the target intrinsics, retain its camera-axis depth, and drop projections outside the crop.

\paragraph{Model-specific preprocessing.}
We apply no common upper bound to the perturbed depths. \method{} follows Appendix~\ref{app:grid}. SemoDepth keeps the nearest positive depth per pixel and clips at 120~m on nuScenes and 80~m on ZJU and VoD. It randomly subsamples to 512 occupied pixels when needed. We fix the batch order and size (four) and seed PyTorch before each SemoDepth forward pass with 20261218 plus the batch's first frame index.

\subsection{Absolute and Relative Errors}\label{app:perturbation}

\paragraph{Within-frame shuffling.}
SemoDepth and \method{} share permutations and donor frames. Raster fusion uses separate permutations (seed $1234$ plus the frame index). Its MAE changes by $-0.01\%$, $+0.03\%$ and $+0.16\%$ under shuffling on nuScenes, ZJU and VoD (computed before rounding).

\begin{figure}[!ht]
\centering
\includegraphics[width=\linewidth]{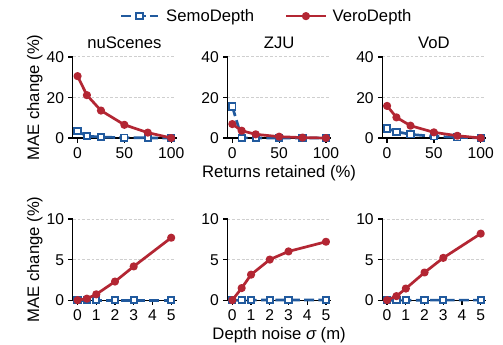}
\caption{\textbf{Relative change under degraded radar.} Change in MAE from each model's clean input for the same runs as Fig.~\ref{fig:radarcurves}. The two rows use different vertical scales.}
\label{fig:sensitivityrelative}
\end{figure}

\paragraph{Absolute errors.} SemoDepth has lower MAE than \method{} under shuffling on VoD and scan replacement on ZJU and VoD (Table~\ref{tab:abserror}). With thinning or additive noise, \method{} retains lower MAE even where its relative increase is larger (Figs.~\ref{fig:radarcurves} and~\ref{fig:sensitivityrelative}).

\begin{table}[!ht]
\centering
\caption{\textbf{Absolute errors under each radar perturbation.} Validation MAE / RMSE (mm) at 80~m. Bold marks the lowest error per row and metric. Dashes: not tested. We evaluate the clean rows anew, so they can differ by 0.1~mm from other tables.}
\label{tab:abserror}
\small\setlength{\tabcolsep}{1pt}\renewcommand{\arraystretch}{1.16}
\begin{tabular*}{\linewidth}{@{\extracolsep{\fill}}lrrr@{}}
\toprule
Input & Raster fusion & SemoDepth & \method{}\\
\midrule
\multicolumn{4}{@{}l}{\emph{nuScenes}}\\
Clean & 948.5 / 3254.8 & 1284.6 / 3950.6 & \textbf{862.5} / \textbf{3091.4}\\
Removed & \textbf{956.3} / \textbf{3314.0} & 1327.4 / 4071.8 & 1125.8 / 3770.8\\
Shuffled & \textbf{948.4} / \textbf{3256.2} & 1285.0 / 3952.1 & 1021.8 / 3425.0\\
Replaced & -- & 1290.3 / 3968.3 & \textbf{1183.0} / \textbf{3805.1}\\
\midrule
\multicolumn{4}{@{}l}{\emph{ZJU-4DRadarCam}}\\
Clean & 820.6 / 2740.7 & 889.6 / 2836.4 & \textbf{805.3} / \textbf{2724.9}\\
Removed & \textbf{823.8} / 2741.2 & 1028.0 / 2925.8 & 860.7 / \textbf{2738.0}\\
Shuffled & \textbf{820.9} / 2740.8 & 889.9 / 2836.7 & 863.3 / \textbf{2739.5}\\
Replaced & -- & \textbf{890.2} / 2837.5 & 909.7 / \textbf{2759.7}\\
\midrule
\multicolumn{4}{@{}l}{\emph{View-of-Delft}}\\
Clean & 2798.0 / 6128.8 & 2749.4 / 6115.8 & \textbf{2460.1} / \textbf{5889.8}\\
Removed & \textbf{2804.2} / \textbf{6141.5} & 2878.8 / 6192.3 & 2849.3 / 6156.0\\
Shuffled & 2802.4 / 6136.7 & \textbf{2751.4} / \textbf{6119.7} & 2876.9 / 6187.1\\
Replaced & -- & \textbf{2770.9} / \textbf{6132.7} & 3062.0 / 6413.9\\
\bottomrule
\end{tabular*}
\end{table}

\section{Additional Analyses}\label{sec:diagnosis}
This section examines the roles of the initial belief, visual context and the readout. Unless noted, we intervene on frozen models, so the results describe what the trained networks rely on, not what a retrained variant would achieve.

\subsection{Belief Initialization, Interventions and Depth Priors}\label{app:priors}

\paragraph{Belief initialization and refinement.}
On VoD, we intervene on the initial logits, the visual corrections $h_s$ in Eq.~\eqref{eq:propagate}, or the feedback projections in Eq.~\eqref{eq:feedback} on 256 evenly spaced frames with BF16 autocast. Replacing the initial distribution with a uniform one raises MAE by 1047.8~mm (paired 95\% frame bootstrap interval $[947.5, 1147.5]$, 10,000 draws). Substitution from another frame, offset by 100 positions cyclically, costs 1185.3~mm. Sharpening or flattening the initial distribution with temperatures 0.5 and 2 costs 274.8 and 179.2~mm. Thus even a broad initial distribution carries image-specific information.

Disabling all three visual corrections raises MAE by 582.5~mm (Table~\ref{tab:chain44}). Their individual effects vary. Zeroing $h_8$ alone slightly improves MAE with radar ($-9.2$~mm, interval $[-17.6,-1.0]$). This intervention retains the stride-8 radar update, which Table~\ref{tab:access} tests separately. The results support the refinement sequence as a whole without establishing that every visual correction is necessary.

\begin{table}[!ht]
\centering\small\setlength{\tabcolsep}{3pt}
\caption{\textbf{The initial belief and visual corrections matter with and without radar.} Change in MAE (mm) on 256 VoD validation frames. Each column uses its own reference. The first column retains both radar verifiers with the full scan. The second masks all returns.}
\label{tab:chain44}
\begin{tabular*}{\linewidth}{@{\extracolsep{\fill}}lrr@{}}
\toprule
Change & Radar on & Radar off\\
\midrule
Reference MAE & 2454.3 & 2839.5\\
\midrule
Uniform initial belief & $+1047.8$ & $+1456.8$\\
Zero $h_{16}$ & $+112.2$ & $+232.5$\\
Zero $h_8$ & $-9.2$ & $+11.1$\\
Zero $h_4$ & $+21.3$ & $+12.4$\\
Zero all three corrections & $+582.5$ & $+758.8$\\
Uniform start, zero all three & $+4304.3$ & $+7121.0$\\
Zero all feedback projections & $+5.8$ & $+2.2$\\
\bottomrule
\end{tabular*}
\end{table}

\paragraph{Depth priors and reference-directed shifts.}
We freeze the seed-0 epoch-50 ZJU model and intervene on the initial belief on 96 fixed validation frames, which we use only for diagnosis.

We deposit 64 metric samples from Depth Anything~3 (DA3)~\cite{da3} per coarse cell into adjacent log-depth bins, then smooth with a Gaussian ($\sigma=2$ bins). All cells have valid samples. We either replace the native belief or mix in 25\% of this distribution. Normal inference uses neither.

\begin{table}[!ht]
\centering\small
\caption{\textbf{A better initial depth does not lower the final error of the frozen decoder.} MAE (mm) on the same 96 ZJU validation frames. The shifts use validation reference depth solely for diagnosis.}
\label{tab:oracle}
\begin{tabular}{lrr}
\toprule
Initial belief & Initial MAE & Final MAE\\
\midrule
Native & 5701.1 & \textbf{857.1}\\
DA3 mixture (25\%) & 4886.5 & 1201.3\\
DA3 replacement & \textbf{3554.8} & 2331.6\\
Native shift (target 25\%) & 5557.2 & 916.8\\
Native shift (target 50\%) & 5543.5 & 926.0\\
Native shift (target 100\%) & 5536.3 & 933.0\\
\bottomrule
\end{tabular}
\end{table}

The DA3 prior improves the initial estimate but redistributes probability mass across depth bins (Table~\ref{tab:oracle}). To preserve the native probability values, we also shift bins by integer offsets toward the pooled sparse reference depth. Circular shifts wrap at most 0.5\% of the mass per cell, so even the 100\% target moves the distribution by only 0.63 bins on average. Each intervention lowers initial MAE but raises final MAE.

\paragraph{Directional edge recall.}
For the residual analysis in Appendix~\ref{sec:freq}, we pool horizontal and vertical pairs four pixels apart across the 96 ZJU frames. Both reference depths must lie in $(0.5,80]$~m. Let $d$ and $h$ be the signed differences of log reference depth and log predicted depth in the same direction, respectively. We use predictions clipped to $[0.5,120]$~m before taking logs. Among pairs with $|d|>0.12$, recall is the fraction with $|h|>0.06$ and $hd>0$.

\subsection{Visual Features and Long-Range Context}\label{app:visual}

\paragraph{Visual features.}
In Table~\ref{tab:skip44}, zeroing the global branch removes its entire stride-32 output. Bypassing the Transformer retains the input and output projections. We also test broadcasting the spatial mean of its output. We zero each skip only at decoder concatenation. Removing the stride-16 skip has the largest effect among the four skips on all three datasets.

\begin{table}[!ht]
\centering\small\setlength{\tabcolsep}{2pt}
\caption{\textbf{Dependence on visual features in the decoder.} Changes in MAE (mm) on 256 evenly spaced validation frames per dataset with a fixed scan. Each row changes one part of the original network.}
\label{tab:skip44}
\begin{tabular*}{\linewidth}{@{\extracolsep{\fill}}lrrr@{}}
\toprule
Modification & nuScenes & ZJU & VoD\\
\midrule
Zero global branch & 52.3 & 297.2 & 298.8\\
Bypass Transformer & 88.1 & 225.0 & 233.2\\
Spatially average its output & 34.5 & 121.4 & 38.6\\
Bypass stride-16 axial block & 852.7 & 117.3 & 102.2\\
Bypass stride-8 axial block & 368.8 & 59.4 & $-3.5$\\
Bypass both axial blocks & 1104.7 & 175.6 & 124.2\\
\midrule
Zero stride-16 skip & 224.8 & 1127.8 & 343.1\\
Zero stride-8 skip & 118.0 & 234.1 & 28.3\\
Zero stride-4 skip & 71.8 & 89.3 & $-1.0$\\
Zero stride-2 skip & 54.4 & 68.6 & 8.4\\
Zero all four skips & 540.2 & 1861.6 & 428.2\\
\bottomrule
\end{tabular*}
\end{table}

\paragraph{Dependence on long-range visual context.}
\label{sec:axial-analysis}
We isolate the spatial interaction in the axial attention modules at strides 16 and 8 by changing only the attention matrices, retaining trained projections, normalization, residual gates, and value features. On 256 evenly spaced validation frames per dataset, we compare identity, uniform, local-only ($|i-j|\leq2$), long-range-only ($|i-j|>2$), and attention matrices from another frame. We normalize the rows of masked matrices. The reference uses the same explicit attention implementation without intervention. Its aggregate MAE differs from the native implementation by less than 0.05~mm in BF16, although individual predictions are not numerically identical.

\begin{table}[!ht]
\centering\small\setlength{\tabcolsep}{4pt}
\caption{\textbf{Long-range attention carries most of the benefit.} Change in MAE (mm) when we intervene on both axial attention stages, relative to unmodified explicit attention. Positive is worse.}
\label{tab:axial}
\begin{tabular}{lrrr}
\toprule
Attention matrix & nuScenes & ZJU & VoD\\
\midrule
Identity & 1163.0 & 366.5 & 85.1\\
Uniform & 892.2 & 124.1 & 59.9\\
Local only & 1101.3 & 266.5 & 69.6\\
Long-range only & 18.4 & 35.5 & 3.8\\
Other frame & 343.1 & 147.9 & 36.5\\
\bottomrule
\end{tabular}
\end{table}

Restricting both stages to local attention raises MAE by 129.3\%, 33.6\% and 2.8\% on nuScenes, ZJU and VoD, respectively (Table~\ref{tab:axial}). Retaining only long-range interactions costs much less. Replacing the attention maps with those of another frame also raises MAE, which suggests that learned image-dependent relationships contribute beyond generic spatial aggregation. The paired frame-bootstrap 95\% intervals for local-only attention are $[1049.7, 1154.1]$, $[257.0, 276.0]$ and $[54.5, 84.6]$~mm, respectively. The results do not establish why this dependence differs across datasets.

\subsection{Cross-Dataset Initialization}\label{app:inittransfer}

We initialize the full model with the nuScenes EMA weights from epoch~11, reset the optimizer and learning rate schedule, and fine-tune all weights on VoD. At epoch~4, validation MAE already reaches 2419.9~mm, below the best value of 2460.1~mm for the standard seed-0 run. Table~\ref{tab:crossinit} compares the validation-selected checkpoints. With additional source data and full-model fine-tuning, this comparison cannot separate radar verification from visual pretraining.

\begin{table}[!ht]
\centering
\caption{\textbf{Initialization from nuScenes lowers error on VoD.} VoD validation errors (mm) at 80~m. Epochs count VoD training only.}
\label{tab:crossinit}
\small\setlength{\tabcolsep}{3pt}
\begin{tabular*}{\linewidth}{@{\extracolsep{\fill}}lrrr@{}}
\toprule
Initialization & Epoch & MAE & RMSE\\
\midrule
Standard & 18 & 2460.1 & 5889.8\\
nuScenes $\rightarrow$ VoD & 15 & \textbf{2221.7} & \textbf{5525.0}\\
\bottomrule
\end{tabular*}
\end{table}

\subsection{Full-Resolution Residual Analysis}\label{sec:freq}

On the same 96 ZJU frames (Table~\ref{tab:oracle}), we split $r$ in Eq.~\eqref{eq:readout} into a Gaussian-smoothed residual $r_L$ and $r_H=r-r_L$. We use replicate padding, $\sigma$ from 2 to 16 pixels and radius $\lceil3\sigma\rceil$. We evaluate each component with the original base. The decomposition is scale-dependent and not orthogonal, so MAE improvements are not additive.

\begin{table}[!ht]
\centering\small
\caption{\textbf{Both residual components lower error, and the low-frequency part contributes more.} MAE (mm) on the 96-frame subset for native predictions and for the 100\% reference-directed initial shift (Oracle). Gaussian $\sigma=8$ pixels.}
\label{tab:freq}
\begin{tabular}{lrr}
\toprule
Readout & Native & Oracle\\
\midrule
Base only & 1535.1 & 1472.9\\
Base + image-mean residual & 1317.2 & 1381.8\\
Base + low-frequency residual & 1151.4 & 1213.3\\
Base + high-frequency residual & 1431.8 & 1360.8\\
Base + full residual & \textbf{857.1} & \textbf{933.0}\\
\bottomrule
\end{tabular}
\end{table}

Table~\ref{tab:freq} shows that the full-resolution decoder performs substantial metric correction in addition to boundary refinement. At $\sigma=8$, retaining the low-frequency residual reduces signed bias from $-1037$ to $-126$~mm, whereas the high-frequency component alone leaves it at $-1025$~mm. Conversely, on valid reference pairs four pixels apart, directional edge recall (Appendix~\ref{app:priors}) rises from 43.8\% without residual to 52.5\% with the high-frequency component, compared with 47.3\% using only the low-frequency component. These statistics describe sparse depth discontinuities only.

\begin{table}[!ht]
\centering\small
\caption{\textbf{Most of the change comes from the base.} MAE (mm) after exchanging the base belief and residual components ($\sigma=8$) between forward passes. N: native, O: oracle shift.}
\label{tab:swap}
\renewcommand{\arraystretch}{0.95}
\begin{tabular}{cccr}
\toprule
Base & Low & High & MAE\\
\midrule
N & N & N & \textbf{857.1}\\
N & N & O & 858.7\\
N & O & N & 858.0\\
N & O & O & 859.9\\
O & N & N & 928.3\\
O & N & O & 930.0\\
O & O & N & 931.1\\
O & O & O & 933.0\\
\bottomrule
\end{tabular}
\end{table}

Exchanging components between forward passes (Table~\ref{tab:swap}) localizes most of the change to the base. Holding the native residual fixed, replacing the base raises MAE by 71.2~mm. Recomputing the residual adds 4.7~mm. The native residual thus appears adapted to the native base. On the same frames, removing radar costs 57.1~mm with native initialization and 75.5~mm with the largest reference-directed shift.

\section{Depth Discontinuities and Remaining Challenges}\label{app:surfaces}
This section locates the remaining errors and tests whether the belief already contains the correct depth where they occur.

\subsection{Error Concentration near Depth Discontinuities}\label{app:discontinuities}

\paragraph{Sampling.}
We evaluate the frozen full model on ZJU and VoD, sampling 256 evenly spaced validation frames per dataset. For a LiDAR sample at depth $z$, we mark the pixel if another valid sample at depth $z'$ lies within a Euclidean image distance of six pixels and $\max(z,z')/\min(z,z')>1.5$. Both depths must lie in $(0,80]$~m. This rule identifies nearby measurements at different depths but not the exact position of the transition.

\begin{table}[!ht]
\centering
\caption{\textbf{A small share of pixels near depth discontinuities carries much of the error.} Shares refer to marked pixels. MAE is in mm. The last two rows use exactly the same marked pixels.}
\label{tab:surface}
\small
\begin{tabular*}{\linewidth}{@{\extracolsep{\fill}}lrr@{}}
\toprule
Quantity & ZJU & VoD\\
\midrule
Valid pixels & 11,342,142 & 3,001,117\\
Marked pixels & 1,334,593 & 196,824\\
Share of valid pixels & 11.8\% & 6.6\%\\
Share of total absolute error & 57.4\% & 29.6\%\\
\midrule
Final MAE, unmarked & 379.2 & 1839.9\\
Final MAE, marked & \textbf{3831.9} & 11028.0\\
Best of two peaks, marked & 3881.6 & \textbf{9695.1}\\
\bottomrule
\end{tabular*}
\end{table}

\paragraph{Aggregation.}
We pool valid pixels across frames to measure each group's share of total absolute error (Table~\ref{tab:surface}). The main evaluation instead weights frames equally. The fraction of marked pixels depends on LiDAR sampling density as well as scene geometry, so we compare groups within each dataset.

\subsection{Coverage of Competing Depth Hypotheses}\label{app:peaks}

We bilinearly interpolate the stride-4 belief at each pixel and take the two highest local maxima across the 128 bins. We refine each interior peak by parabolic interpolation, limiting the offset to half a bin. If only one peak exists, we use it for both candidates. We clip predictions to $[0.5,80]$~m and use the reference to choose the candidate with smaller absolute error. This diagnostic cannot fall back to the continuous output, which includes a learned residual.

On VoD, choosing the better peak reduces MAE by 1332.9~mm at marked pixels. On ZJU, even perfect selection within this pair leaves MAE 49.7~mm above the continuous output. The comparison bounds the performance of a selector restricted to these peaks. A decoder that can revise the candidate depths has more flexibility.